\documentclass{article}
\usepackage[T1]{fontenc}
\usepackage[utf8]{inputenc}
\usepackage{microtype}
\usepackage{graphicx}
\usepackage{booktabs,tabularx,array}
\usepackage{xcolor}
\usepackage{colortbl,multirow}
\usepackage{xurl}
\usepackage{hyperref}
\usepackage[preprint]{icml2027}
\usepackage{amsmath,amssymb}
\usepackage{enumitem}
\usepackage{textcomp,listings}
\setlist{itemsep=2pt,topsep=3pt,parsep=0pt,partopsep=0pt}
\newcolumntype{L}{>{\raggedright\arraybackslash}X}

\icmltitlerunning{Heuristic Learning for Time Series Forecasting}

\makeatletter\newcommand{\otheremails}[1]{\g@addto@macro\icmlcorrespondingauthor@text{. Emails of the other authors: #1}}\makeatother

\usepackage{pifont}
\definecolor{apA}{HTML}{F5F5F7}
\definecolor{apBest}{HTML}{D95F03}
\definecolor{apB}{HTML}{E6F0F8}
\definecolor{apC}{HTML}{FDEEE2}
\definecolor{apG}{HTML}{A3A8B1}
\definecolor{apHead}{HTML}{E4E7EC}
\definecolor{apNo}{HTML}{C0506A}
\definecolor{apO}{HTML}{D95F03}
\definecolor{apSec}{HTML}{2269A6}
\definecolor{apYes}{HTML}{2C8C7C}

\definecolor{tabHead}{HTML}{E4E7EC}
\definecolor{tabA}{HTML}{F5F5F7}
\definecolor{tabB}{HTML}{E6F0F8}
\definecolor{tabC}{HTML}{FDEEE2}
\definecolor{barA}{HTML}{A3A8B1}
\definecolor{barB}{HTML}{367FBA}
\definecolor{barC}{HTML}{D95F03}
\definecolor{tabBest}{HTML}{D95F03}
\definecolor{tabSecond}{HTML}{2269A6}
\definecolor{apBand}{HTML}{EFEFEF}
\usepackage{float}
\usepackage{placeins}

\begin{document}

\twocolumn[
\icmltitle{Heuristic Learning for Time Series Forecasting: \\ Beating Neural Forecasters with Code and Common Sense}
\begin{icmlauthorlist}
\icmlauthor{Du Yin}{unsw}
\icmlauthor{Yue Tan}{griffith}
\icmlauthor{Lindong Xie}{polyu,unsw}
\icmlauthor{Jing Du}{unsw,auckland}
\icmlauthor{Xiachong Lin}{unsw}
\icmlauthor{Ruiyi Yang}{unsw}
\icmlauthor{Wilson Wongso}{unsw}
\icmlauthor{Toan Nguyen}{unsw}
\icmlauthor{Xiaobao Song}{hkustgz}
\icmlauthor{Hao Xue}{hkustgz,unsw}
\icmlauthor{Flora Salim}{unsw}
\end{icmlauthorlist}
\icmlaffiliation{unsw}{University of New South Wales, Sydney, Australia}
\icmlaffiliation{griffith}{Griffith University, Brisbane, Australia}
\icmlaffiliation{polyu}{The Hong Kong Polytechnic University, Hong Kong SAR, China}
\icmlaffiliation{auckland}{University of Auckland, Auckland, New Zealand}
\icmlaffiliation{hkustgz}{Hong Kong University of Science and Technology (Guangzhou), Guangzhou, China}
\icmlcorrespondingauthor{Du Yin}{du.yin@unsw.edu.au}
\otheremails{\{\mbox{jing.du2},\hfil\break \mbox{w.wongso}, \mbox{toan.nguyen}, \mbox{flora.salim\}@unsw.edu.au}, \{\mbox{dawn.lin},\hfil\break \mbox{ruiyi.yang\}@student.unsw.edu.au}, \mbox{yue.tan@griffith.edu.au},\hfil\break \mbox{lindong.xie@connect.polyu.hk}, \mbox{haoxue@hkust-gz.edu.cn}}
\icmlkeywords{time series forecasting, large language models, program synthesis, heuristic learning}
\vskip 0.3in
]
\printAffiliationsAndNotice{}

\begin{abstract}
Neural networks forecast time series well because they learn the behaviour of real series from data. We ask whether a large language model (LLM) can write such knowledge down as a program instead. In HeurTS, the LLM reads the past of a dataset and writes a forecaster that contains no trained weights and runs without the LLM. The LLM knows sound methods but not always when they apply, so we let it study its early errors and write down eleven short observations on the behaviour of real series. On seven standard datasets, the average forecast of programs by two LLMs has a 9.0\% lower squared error than the best of thirteen models trained on the same data. On data recorded after the knowledge cutoff of both LLMs, it is more accurate than six pretrained models, and the programs improve every one of these models when they correct its forecasts. Since the programs can be read, we also show which of their rules make them accurate.
\end{abstract}

{\small\noindent Project page: \url{https://lixus7.github.io/HeurTS/}\par}

\section{Introduction}
\label{sec:intro}

On a Friday afternoon, a traffic centre wants to know how busy a freeway will be on Saturday morning. A forecaster that sees only the last two and a half days has no example of a weekend, and it may simply repeat the morning rush hour of the working days. Neural networks avoid this mistake if they have learned about weekends from data \citep{jiang2021dltraff,liu2023staeformer}. Some are trained on each dataset separately, such as PatchTST \citep{nie2023patchtst}. Others are pretrained once on a large collection of series, such as Chronos-2 \citep{ansari2025chronos2} and TimesFM \citep{das2024decoder}. In both cases, the knowledge about real series is stored in weights that were fitted to data.

Much of this knowledge can also be put into words. A person can say that a freeway has no rush hour on a Saturday, or that shops close at Christmas. A large language model (LLM) knows such facts too, and it can write code. Can an LLM write down its knowledge of time series as a program, and can this program compete with neural networks although it has no trained weights?

\begin{figure}[t]
\centering
\includegraphics[width=\columnwidth]{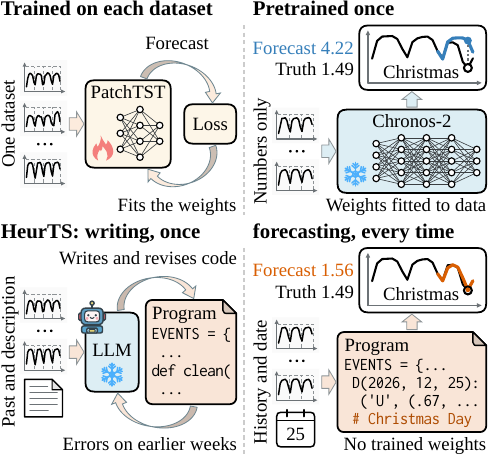}
\caption{Comparison of HeurTS with trained and pretrained networks. In HeurTS, an LLM reads the past of a dataset and writes a program without trained weights, which then forecasts without the LLM. The curves show daily riders of the New York subway in millions. The program sets Christmas Day to .67 of a normal Sunday, which the code calls U.}
\label{fig:intro}
\end{figure}

Recent work shows that LLMs can improve programs when they see a score for each version. FunSearch \citep{romera2024funsearch} and AlphaEvolve \citep{novikov2025alphaevolve} find new heuristics and algorithms in this way. \citet{weng2026beating} calls the idea \emph{heuristic learning}, because feedback changes source code directly instead of the weights of a network. \citet{deng2026failures} show that single failures tell an LLM more than an average score, and use them to refine ECG classifiers. In forecasting, such loops have revised a forecasting library \citep{aygun2025era} and the code that trains a model \citep{xu2026seats}. On freeway data, \citet{miao2026tsrsi} trace the gain of programs found by such a loop to a weekly cycle, which a simple choice on validation data finds as well. We study the knowledge that an LLM needs before it writes a forecaster, and the gain from reading the past of a dataset.

We propose \textbf{HeurTS}, in which an LLM writes the forecaster as ordinary source code (Figure~\ref{fig:intro}). The code runs on a CPU without calling the LLM again, and it contains constants instead of trained weights. The LLM chose most of these constants, whereas a small automatic search on practice data set about thirty of those in the general program (Appendix~\ref{app:tests}). The first programs that we obtained use sound methods but lack common sense about when a method applies. For example, a program that copies last week into the next one forecasts an empty road again seven days after a public holiday. We let an LLM trace such errors to the knowledge that was missing and state it in words. The result is eleven short \emph{observations} about the behaviour of real series. With these observations and feedback on practice data, two LLMs develop one \emph{general program}, HeurTS-General. On average over seven standard datasets, this single program is as accurate as PatchTST trained on each of them.

A general program cannot capture the special features of one dataset. We therefore let the LLM read the earlier part of a dataset and write a \emph{tailored program} for it, HeurTS-Tailored. In this program, the LLM combines patterns in the data with its prior knowledge about roads, weather or shops. When we average the forecasts of two tailored programs, one by each LLM, the squared error on the seven standard datasets is 9.0\% lower than that of the best of thirteen models trained on the same data. On eleven standard datasets, it is 18.0\% lower than that of Chronos-2 when every method reads the longest history it can use.

However, LLMs may have seen these public datasets. We therefore also collected fifty-four public sources and scored only values recorded after the knowledge cutoff of both LLMs. On these sources, the tailored programs are more accurate than each of six pretrained models.

Our contributions are as follows.
\begin{itemize}
  \item We show that programs written by an LLM, without trained weights, can forecast more accurately than networks trained on the same data.
  \item We identify knowledge that an LLM leaves out when it writes one forecaster for all kinds of series, and we state it as eleven observations that anyone can read.
  \item We show that on data recorded after the knowledge cutoff, tailored programs are more accurate than six pretrained models, and that they improve each of these models when they correct its forecasts.
  \item We take programs apart and compare those of two LLMs, which shows why the programs are accurate and which rules both LLMs use without seeing each other's work.
\end{itemize}

\section{Related Work}
\label{sec:related}

\begin{figure*}[t]
\centering
\includegraphics[width=\textwidth]{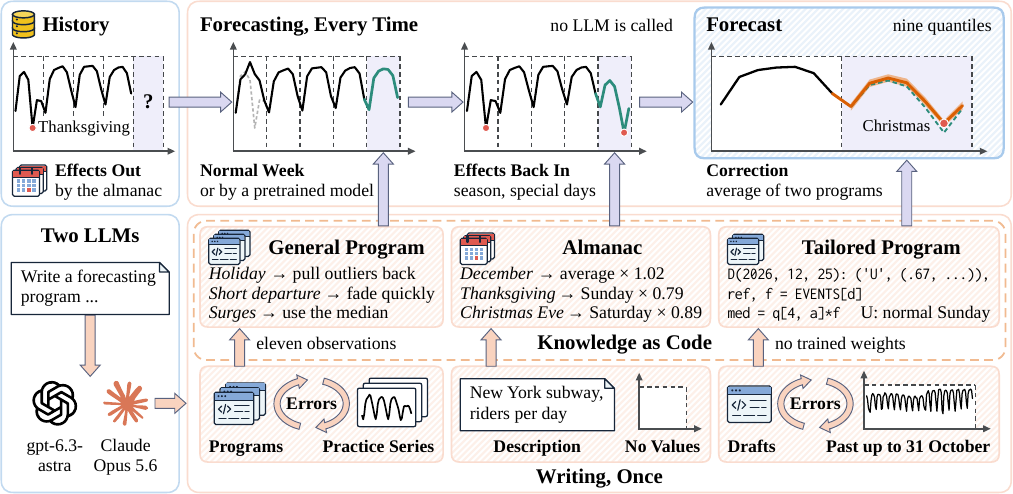}
\caption{Overview of HeurTS. The LLMs write their knowledge of forecasting down as code once, where gpt-6.3-astra writes the almanac and Claude Opus 5.6 the observations. Afterwards only this code makes the forecasts. Pale orange arrows show the writing and violet arrows show the forecasting. In the example from the New York City subway, the history is black, the forecast before the correction is teal, and the final forecast is dark orange.}
\label{fig:overview}
\end{figure*}

\paragraph{Time series forecasting.} Many networks are trained on each dataset separately. Informer \citep{zhou2021informer}, Autoformer \citep{wu2021autoformer}, PatchTST \citep{nie2023patchtst} and iTransformer \citep{liu2024itransformer} build on the Transformer, and DLinear \citep{zeng2023dlinear} shows that linear models can compete with such networks. Other networks carry knowledge about series in their structure. SCNN \citep{deng2024scnn} and SSCNN \citep{deng2024parsimony} split a series into long-term, seasonal and short-term components, and ST-Norm \citep{deng2021stnorm} and TTS-Norm \citep{deng2023ttsnorm} separate its parts by normalisation. FOCUS \citep{niu2025focus} summarises similar segments by prototypes, and GMRL \citep{deng2023gmrl} and the framework of \citet{deng2023mvmt} model the differences between times and places. CycleNet \citep{lin2024cyclenet}, SparseTSF \citep{lin2024sparsetsf}, PhaseFormer \citep{niu2026phaseformer} and PhaseFormer+ \citep{niu2026phaseformerplus} make use of the cycle of a series, and FAN \citep{dong2025fan} builds periodic functions into its layers. Networks for traffic \citep{jiang2021dltraff} also learn how sensors relate to each other \citep{yin2023mtmgnn,liu2023staeformer,gao2024stdmae,yin2024curriculum}, how they differ \citep{dong2024himnet} and how flow relates to speed \citep{yin2026deco}. Long records show how the sensors change over the years \citep{yin2025xxltraffic,yin2026evoxxltraffic}, and EvoST \citep{yin2026evost} adapts a trained network to these changes. For probabilistic forecasts, DeepL\'evy \citep{yang2026deeplevy} learns distributions with heavy tails, and STOAT \citep{yang2025stoat} includes the relations between regions.

Chronos \citep{ansari2024chronos}, TimesFM \citep{das2024decoder} and Moirai \citep{woo2024unified} are instead pretrained on large collections of series. In all these models, people design the structure and training fits the weights, whereas in HeurTS the LLM writes the structure together with most of the constants. FLAIR \citep{honda2026flair} needs no training and applies one fixed procedure to all series. In HeurTS-General, an LLM writes such a procedure. HeurTS-Tailored can be combined with any of these forecasters.

\paragraph{Knowledge of LLMs in forecasting.} LLMTime \citep{gruver2023llmtime} lets an LLM continue a series as text. AutoElicit \citep{capstick2025autoelicit} turns the description of a task into prior distributions for a linear model. RuleCast \citep{piao2026rulecast} asks for rules that a series must obey, for example that a closed store has no sales, and keeps those that improve a pretrained forecaster on past data. TESS \citep{li2026tess} lets an LLM turn text into quantities that a forecaster can use, such as a shift of the mean. TopoBrick \citep{lin2026topobrick} lets an agent select external variables for sensors in buildings. UPLOTS \citep{yin2026uplots} uses a pretrained language model to generate series that meet given constraints. Forecasters have long used knowledge about holidays, from rules for electricity demand \citep{arora2013anomalous} to the holiday lists of Prophet \citep{taylor2018prophet}. In these methods people supply the knowledge, whereas in HeurTS the LLM does.

\paragraph{Programs written by LLMs.} FunSearch \citep{romera2024funsearch}, Evolution of Heuristics \citep{liu2024eoh} and AlphaEvolve \citep{novikov2025alphaevolve} let an LLM propose programs and keep those with good scores. LLM-SR \citep{shojaee2025llmsr} searches for scientific equations in this way and fits their constants to data. \citet{li2024automated} let an LLM propose and criticise statistical models, and CAAFE \citep{hollmann2023caafe} lets it write features for tabular data. EVIL \citep{berghaus2026evil} evolves small programs for event prediction and imputation. \citet{weng2026beating} obtains an image classifier without a neural network. RecursiveECG \citep{deng2026failures} lets an LLM revise an ECG classifier that afterwards runs without the LLM.

In forecasting, AutoSTF \citep{lyu2025autostf} searches for the architecture of a network without an LLM. ERA \citep{aygun2025era} improves a forecasting library in a tree search with more than a thousand nodes, guided by validation scores on the benchmark GIFT-Eval. SEATS \citep{xu2026seats} revises programs that train forecasting models, and BuildEvo \citep{lin2025buildevo} revises rules that forecast the energy use of buildings. TS-RSI \citep{miao2026tsrsi} uses one program per dataset to compute features for a ridge regression that corrects a cyclic forecaster. CodeCast \citep{zhang2026codecast} trains a small LLM to write code that brings accompanying text, such as news, into the forecast of a pretrained model. HeurTS uses LLMs as they are, and its programs forecast on their own, without a fitted model.

\section{HeurTS}
\label{sec:method}

\subsection{Problem Formulation}
\label{sec:problem}

A forecaster $F$ receives the recent values $x$ of one series, which we call its \emph{history}, the number of steps $H$ to forecast, and basic facts $c$ such as the dates and the sampling interval. For every future step it returns nine quantiles from 10\% to 90\%, which describe the likely range of the value and include the median. In HeurTS, an LLM writes the source code of $F$ once, after which the code is locked and every forecast comes from running it. Figure~\ref{fig:overview} shows this division of work.

We call a forecaster \emph{trained} if it stores weights that gradient descent or a regression has fitted to data. A HeurTS program stores no such weights, although it does contain constants, such as ``early on a Saturday, a road has about half the traffic of a working day''. The LLM wrote most of them by hand, sometimes after it had looked at data, calculated a statistic or compared a few values on earlier weeks. About thirty constants of the general program come from a small automatic search on practice series, and its accuracy hardly changes when most of them are set back to default values (Appendix~\ref{app:tests}). When a program runs, it may also compute quantities from the history that it receives, such as the average level of the last week or a small regression on it.

\begin{table}[t]
\centering
\caption{Examples of the observations that the LLM makes about real series, with a remedy for each. Table~\ref{tab:obsall} lists all eleven. Black is the history, teal a forecast with the usual mistake, and orange the remedy. The curves are sketches.}
\label{tab:obs}
\includegraphics[width=\columnwidth]{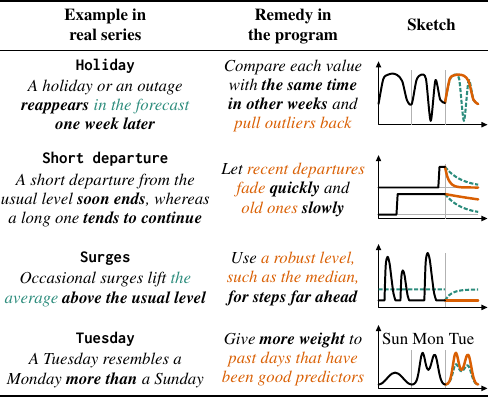}
\end{table}

\subsection{Observations and the General Program}
\label{sec:general}

We first asked an LLM for a program that works on any series, without showing it any data. The programs that it writes follow a sensible plan, in which they make several simple forecasts, check on the given history which of them would have worked well, and weight them accordingly. However, they make errors because they lack knowledge about when a method applies. We therefore let Claude Opus~5.6 \citep{anthropic2026models} study these errors on a set of practice series and write down the missing knowledge. The practice series are separate from the tests except for a few series (Appendix~\ref{app:tests}).

The result is a text with eleven observations. Each one describes a pattern in real series, the usual mistake of a program, and a remedy. Table~\ref{tab:obs} shows four of them, and Appendix~\ref{app:obs} lists all eleven. The text names no dataset and contains no values from any series.

Two LLMs, Claude Opus~5.6 and gpt-6.3-astra \citep{openai2026astra}, read these observations and write new programs. They then develop them further on the practice series, where they see the errors of each version. HeurTS-General, which we also write as $G$, runs several of the resulting programs and combines their forecasts. The same code serves every dataset in our tests without any adjustment.

\begin{figure*}[t]
\centering
\includegraphics[width=\textwidth]{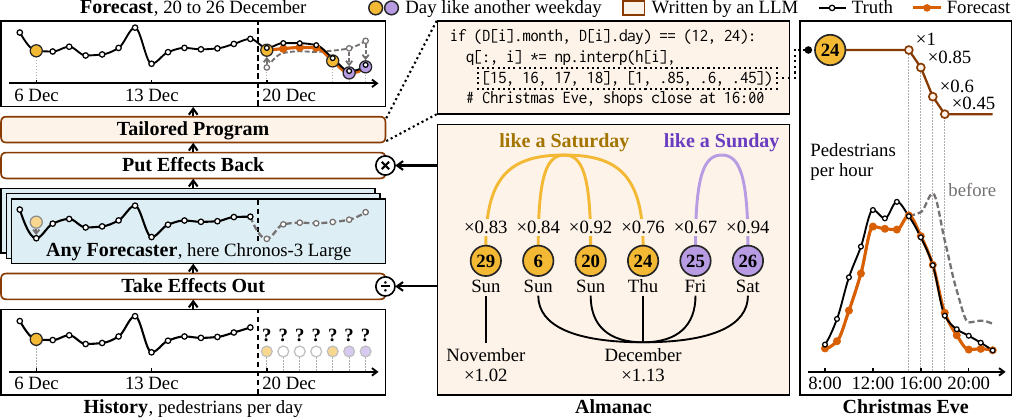}
\caption{Almanac and tailored program around a forecaster, for the pedestrians on a shopping street in Zurich. The almanac takes the effects of the season and of special days out of the history and puts them back after the forecast. The tailored program, here the one by Claude Opus~5.6, then corrects the result. On 24 to 26~December it uses its own hourly profile instead of the forecast. The forecaster can be the general program or any other model, here Chronos-3 Large. The factor of a special day compares it with the weekday that it resembles and combines eight almanacs. Dashed grey lines show the forecast before the effects are put back, and for Christmas Eve the profile before the factors.}
\label{fig:almanac}
\end{figure*}

\subsection{An Almanac of Seasons and Special Days}
\label{sec:almanac}

Some facts about the coming week do not appear in the recent past. For example, a program that has seen a road only in October and November cannot know that it will be empty at Christmas. An LLM does know this, so we let gpt-6.3-astra write the knowledge down. It receives a short description of a data source and no values. From this it writes an \emph{almanac}, which states the usual level of each month and the special days of the year. For pedestrians on a shopping street in Zurich, for example, it raises the count on Black Friday and halves that of a Sunday at Christmas, when shops are closed (Figure~\ref{fig:almanacpage} in Appendix~\ref{app:obs}). We combine several almanacs that were written separately.

Fixed code applies the almanac in three steps (Figure~\ref{fig:almanac}). It removes the effects of the season and of special days from the history, lets a forecaster predict the adjusted series, and puts the effects of the coming days back in. It also scales the effects of special days by the response of the series to earlier ones. The forecaster inside can be $G$ or any other model.

\subsection{Tailored Programs}
\label{sec:tailored}

For a tailored program, the LLM works like an analyst who is new to a dataset. It receives a description of the dataset $d$ and its values up to a fixed date, which lies before the test. For large datasets, the values are those of a sample of the series. It also receives $G$ as a starting point, with the almanac where place and dates are known.

Most tailored programs use the forecast of the starting point and correct it. We write such a program as
\begin{equation}
  T_d[F](x, H, c),
  \label{eq:tailored}
\end{equation}
where $F$ is the forecaster that it calls. The LLM writes $T_d$ with $F=G$, wrapped in the almanac where there is one. Since the program uses $F$ only through its forecasts, we can later replace $G$ by a pretrained model and leave the almanac and the code of $T_d$ as they are. The other programs forecast on their own, as do two thirds of those that gpt-6.3-astra wrote for the recent sources. Each of the two LLMs writes one program per dataset, and on GIFT-Eval one per dataset and sampling interval. HeurTS-Tailored is the average of their two forecasts unless stated otherwise.

\paragraph{Writing loop.} HeurTS-Tailored is built in five steps. An LLM first \emph{proposes} a draft from the description, the history and the starting point. A fixed tool then \emph{evaluates} the draft by replaying forecasts from earlier starting times, and reports its error relative to the starting point for each period. The LLM \emph{revises} the draft in the same session and usually repeats this a few times, without ever seeing a test score. Its instructions are to keep a change only when it has a plausible reason and harms no period, and to treat a gain within 1\% as luck. A script then \emph{checks} every command and file that the LLM used and whether the program returns valid forecasts, after which the program is locked. Finally, we \emph{combine} the forecasts of the two LLMs. Appendix~\ref{app:session} follows one session step by step.

The observations come from the same idea on a higher level, where an LLM reviews the errors of many programs and keeps what they have in common as knowledge for later ones.

\begin{figure}[t]
\centering
\includegraphics[width=\columnwidth]{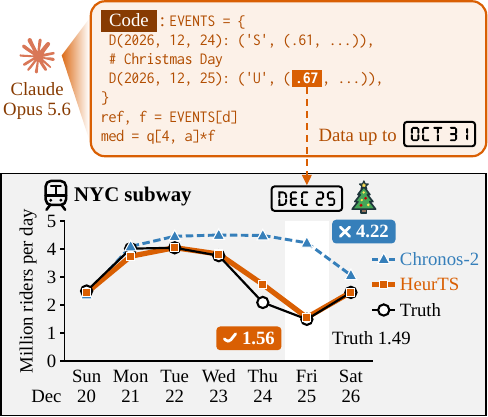}
\caption{A tailored program for the New York City subway. It was written from data up to 31~October, without any Christmas. In the replay, it forecasts the week from the history up to 19~December. The factor .67 is the number of riders on Christmas Day relative to a normal Sunday, for which the letter U stands. It is close to the .68 in the almanac that the LLM received. The letter S stands for a normal day of the same weekday. Among all fifty-four sources, this one has the second largest gain over HeurTS-General with the almanac.}
\label{fig:subway}
\end{figure}

The program in Figure~\ref{fig:subway} uses knowledge that its data do not contain. The LLM had read the daily riders of the New York City subway up to October, without any Christmas, but the almanac in its starting point states that Christmas Day resembles a Sunday with .68 of the riders. The LLM keeps about this ratio but applies it to the level of a normal Sunday, which the program computes from the latest history. Its forecast of 1.56~million riders is close to the truth of 1.49~million. The starting point alone forecasts 1.02~million, because it enlarges the effect after strong responses to earlier holidays, and Chronos-2, which sees only the numbers, expects an ordinary Friday. Appendix~\ref{app:examples} shows the task and the reasoning of the LLM, together with the full program.

\paragraph{Long-history variant.} For the datasets with long horizons (Section~\ref{sec:setup}), each LLM also develops a second version from its first one. This version can read all past values of the dataset when it runs, so it can measure the usual week of each series directly. The forecaster inside it also reads a longer history.

\section{Experimental Setup}
\label{sec:setup}

\paragraph{Benchmarks.} We use three tests (Figure~\ref{fig:tests} in Appendix~\ref{app:tests}). The first one, on \emph{long horizons}, compares the programs with models trained on the same data. It uses eleven standard datasets, namely ETTh1, ETTh2, ETTm1, ETTm2, Weather, ECL, Traffic and four PEMS datasets of freeway traffic, and seven additional datasets on electricity use and cloud servers. The horizons are 96, 192, 336 and 720 steps. The second test is \emph{GIFT-Eval} \citep{aksu2024gift}, a public benchmark with 97 forecasting tasks from seven domains. The third one uses fifty-four \emph{recent sources} such as rivers, fuel prices, city services and software downloads. It scores only values from 1~November 2026 on.

\begin{table*}[t]
\centering
\footnotesize
\setlength{\tabcolsep}{1.6pt}\aboverulesep=0pt\belowrulesep=0pt\renewcommand{\arraystretch}{.72}\setlength{\extrarowheight}{4.44pt}
\caption{Mean squared error on seven standard datasets, averaged over 96, 192, 336 and 720 steps, where lower is better, the best value in a column is orange and the second best is blue. All methods forecast from the last 720 values. The errors of the thirteen trained models come from \citet{asyto}, and we score the other rows on evenly spaced starting times of the larger datasets (Appendix~\ref{app:tests}). The average is the geometric mean over the datasets, its bars start at zero, and the last row compares HeurTS-Tailored with the best trained model of each column.}
\label{tab:trained}
\begin{tabular}{>{\centering\arraybackslash}p{.14in}p{\dimexpr\textwidth-.14in-7\dimexpr.474in\relax-.89in-20\tabcolsep\relax}*{7}{>{\centering\arraybackslash}p{.474in}}p{.89in}}
\toprule
\rowcolor{tabHead}\multicolumn{2}{l}{\textbf{Method}} & \makebox[0pt][c]{\textbf{ETTh1}$\downarrow$} & \makebox[0pt][c]{\textbf{ETTh2}$\downarrow$} & \makebox[0pt][c]{\textbf{ETTm1}$\downarrow$} & \makebox[0pt][c]{\textbf{ETTm2}$\downarrow$} & \makebox[0pt][c]{\textbf{Weather}$\downarrow$} & \makebox[0pt][c]{\textbf{ECL}$\downarrow$} & \makebox[0pt][c]{\textbf{Traffic}$\downarrow$} & \textbf{Average}$\downarrow$ \\
\midrule
\rowcolor{tabA} & FreTS \citep{yi2023frets} & 0.521 & 0.654 & 0.407 & 0.279 & 0.231 & 0.161 & 0.416 & 0.346\hspace{5pt}\textcolor{white}{\rule[-.6pt]{38.5pt}{6.2pt}}\hspace{-38.5pt}\textcolor{barA}{\rule[-.6pt]{38.1pt}{6.2pt}} \\
\rowcolor{tabA} & DLinear \citep{zeng2023dlinear} & 0.453 & 0.515 & 0.365 & 0.292 & 0.241 & 0.160 & 0.449 & 0.330\hspace{5pt}\textcolor{white}{\rule[-.6pt]{38.5pt}{6.2pt}}\hspace{-38.5pt}\textcolor{barA}{\rule[-.6pt]{36.3pt}{6.2pt}} \\
\rowcolor{tabA} & iTransformer \citep{liu2024itransformer} & 0.498 & 0.401 & 0.374 & 0.277 & 0.263 & 0.161 & \textcolor{tabSecond}{0.367} & 0.317\hspace{5pt}\textcolor{white}{\rule[-.6pt]{38.5pt}{6.2pt}}\hspace{-38.5pt}\textcolor{barA}{\rule[-.6pt]{34.9pt}{6.2pt}} \\
\rowcolor{tabA} & FilterNet \citep{yi2024filternet} & 0.451 & 0.383 & 0.373 & 0.269 & 0.235 & 0.180 & 0.387 & 0.311\hspace{5pt}\textcolor{white}{\rule[-.6pt]{38.5pt}{6.2pt}}\hspace{-38.5pt}\textcolor{barA}{\rule[-.6pt]{34.2pt}{6.2pt}} \\
\rowcolor{tabA} & TQNet \citep{lin2025tqnet} & 0.442 & 0.364 & 0.362 & 0.264 & 0.239 & 0.164 & 0.412 & 0.306\hspace{5pt}\textcolor{white}{\rule[-.6pt]{38.5pt}{6.2pt}}\hspace{-38.5pt}\textcolor{barA}{\rule[-.6pt]{33.7pt}{6.2pt}} \\
\rowcolor{tabA} & MixLinear \citep{ma2026mixlinear} & 0.400 & 0.342 & 0.377 & 0.253 & 0.246 & 0.177 & 0.431 & 0.305\hspace{5pt}\textcolor{white}{\rule[-.6pt]{38.5pt}{6.2pt}}\hspace{-38.5pt}\textcolor{barA}{\rule[-.6pt]{33.6pt}{6.2pt}} \\
\rowcolor{tabA} & FreqCycle \citep{zhang2026freqcycle} & 0.421 & 0.364 & 0.352 & 0.254 & 0.227 & 0.159 & 0.420 & 0.298\hspace{5pt}\textcolor{white}{\rule[-.6pt]{38.5pt}{6.2pt}}\hspace{-38.5pt}\textcolor{barA}{\rule[-.6pt]{32.8pt}{6.2pt}} \\
\rowcolor{tabA} & SparseTSF \citep{lin2024sparsetsf} & 0.409 & 0.341 & 0.362 & \textcolor{tabSecond}{0.251} & 0.241 & 0.165 & 0.412 & 0.298\hspace{5pt}\textcolor{white}{\rule[-.6pt]{38.5pt}{6.2pt}}\hspace{-38.5pt}\textcolor{barA}{\rule[-.6pt]{32.8pt}{6.2pt}} \\
\rowcolor{tabA} & CycleNet \citep{lin2024cyclenet} & 0.430 & 0.346 & 0.358 & \textbf{\textcolor{tabBest}{0.249}} & 0.238 & 0.157 & 0.406 & 0.296\hspace{5pt}\textcolor{white}{\rule[-.6pt]{38.5pt}{6.2pt}}\hspace{-38.5pt}\textcolor{barA}{\rule[-.6pt]{32.6pt}{6.2pt}} \\
\rowcolor{tabA} & PatchTST \citep{nie2023patchtst} & 0.427 & 0.349 & 0.355 & \textcolor{tabSecond}{0.251} & 0.224 & 0.159 & 0.396 & 0.294\hspace{5pt}\textcolor{white}{\rule[-.6pt]{38.5pt}{6.2pt}}\hspace{-38.5pt}\textcolor{barA}{\rule[-.6pt]{32.3pt}{6.2pt}} \\
\rowcolor{tabA} & PhaseFormer \citep{niu2026phaseformer} & 0.411 & 0.355 & 0.351 & 0.257 & 0.226 & 0.161 & 0.393 & 0.293\hspace{5pt}\textcolor{white}{\rule[-.6pt]{38.5pt}{6.2pt}}\hspace{-38.5pt}\textcolor{barA}{\rule[-.6pt]{32.2pt}{6.2pt}} \\
\rowcolor{tabA} & FITS \citep{xu2024fits} & 0.414 & \textcolor{tabSecond}{0.334} & 0.357 & \textbf{\textcolor{tabBest}{0.249}} & \textcolor{tabSecond}{0.219} & 0.163 & 0.411 & 0.292\hspace{5pt}\textcolor{white}{\rule[-.6pt]{38.5pt}{6.2pt}}\hspace{-38.5pt}\textcolor{barA}{\rule[-.6pt]{32.1pt}{6.2pt}} \\
\rowcolor{tabA}\multirow{-13}{*}{\rotatebox{90}{Trained on each dataset}} & AsyTO \citep{asyto} & 0.407 & 0.347 & \textcolor{tabSecond}{0.342} & \textbf{\textcolor{tabBest}{0.249}} & 0.221 & \textcolor{tabSecond}{0.156} & 0.402 & \textcolor{tabSecond}{0.289}\hspace{5pt}\textcolor{white}{\rule[-.6pt]{38.5pt}{6.2pt}}\hspace{-38.5pt}\textcolor{barA}{\rule[-.6pt]{31.8pt}{6.2pt}} \\
\midrule
\rowcolor{tabB}\multicolumn{2}{l}{Chronos-2, pretrained \citep{ansari2025chronos2}} & 0.407 & 0.364 & 0.401 & 0.272 & 0.255 & \textcolor{tabSecond}{0.156} & 0.383 & 0.305\hspace{5pt}\textcolor{white}{\rule[-.6pt]{38.5pt}{6.2pt}}\hspace{-38.5pt}\textcolor{barB}{\rule[-.6pt]{33.6pt}{6.2pt}} \\
\midrule
\rowcolor{tabC} & \textbf{HeurTS-General}, one program for all & \textcolor{tabSecond}{0.388} & 0.340 & 0.364 & 0.262 & 0.234 & 0.158 & 0.404 & 0.294\hspace{5pt}\textcolor{white}{\rule[-.6pt]{38.5pt}{6.2pt}}\hspace{-38.5pt}\textcolor{barC}{\rule[-.6pt]{32.3pt}{6.2pt}} \\
\rowcolor{tabC} & \textbf{HeurTS-Tailored}, two per dataset & \textbf{\textcolor{tabBest}{0.366}} & \textbf{\textcolor{tabBest}{0.323}} & \textbf{\textcolor{tabBest}{0.323}} & \textbf{\textcolor{tabBest}{0.249}} & \textbf{\textcolor{tabBest}{0.199}} & \textbf{\textcolor{tabBest}{0.142}} & \textbf{\textcolor{tabBest}{0.322}} & \textbf{\textcolor{tabBest}{0.263}}\hspace{5pt}\textcolor{white}{\rule[-.6pt]{38.5pt}{6.2pt}}\hspace{-38.5pt}\textcolor{barC}{\rule[-.6pt]{28.9pt}{6.2pt}} \\
\rowcolor{tabC}\multirow{-3}{*}{\rotatebox{90}{LLM}} & \textit{vs.\ best trained model} & \makebox[0pt][c]{\textit{($-$8.3\%)}} & \makebox[0pt][c]{\textit{($-$3.4\%)}} & \makebox[0pt][c]{\textit{($-$5.7\%)}} & \makebox[0pt][c]{\textit{(0.0\%)}} & \makebox[0pt][c]{\textit{($-$9.3\%)}} & \makebox[0pt][c]{\textit{($-$9.2\%)}} & \makebox[0pt][c]{\textit{($-$12.2\%)}} & \textit{($-$9.0\%)} \\
\bottomrule
\end{tabular}
\end{table*}

\paragraph{Metrics.} We report the mean squared error (MSE) and the mean absolute error (MAE) on long horizons, and MASE and CRPS elsewhere. The mean absolute scaled error, MASE, divides the mean absolute error of a forecast by the typical change of the series in its past \citep{hyndman2006another}. We use the median forecast and measure this change over one main cycle, for example a day for hourly data. The continuous ranked probability score, CRPS, judges the whole predicted distribution \citep{gneiting2007strictly}. As in GIFT-Eval, we approximate it by the average quantile loss of the nine quantiles. To compare two forecasters over several datasets, we divide their errors on each dataset and take the geometric mean of these ratios. All differences in percent are computed in this way. We call a difference significant if its 95\% interval from a $t$ distribution over the datasets, tasks or sources excludes zero.

\paragraph{Baselines.} For seven of the long-horizon datasets, a recent study by some of us trained thirteen models with the same history of 720 values and the same horizons \citep{asyto}, and we use the errors from the final version of that paper. We run Chronos-2 ourselves on all long-horizon datasets. On the larger ones, we score evenly spaced starting times, which changes the error of a linear model by less than 1\% (Appendix~\ref{app:tests}). On the recent sources we run six pretrained models, which are Chronos-2, Chronos-Bolt Base \citep{amazon2024bolt}, Chronos-3 in the sizes Tiny and Large \citep{chronos2026chronos3}, TiRex-2 \citep{podest2026tirex2} and the 1B version of Toto~2.0 \citep{khwaja2026toto2}. They forecast one series at a time from the same histories as our programs, without covariates or text (Appendix~\ref{app:tests}). On GIFT-Eval we take the official scores of December 2026. Besides Chronos-2, Chronos-Bolt Base and FLAIR, Figure~\ref{fig:gift} shows a selection of models, among them Chronos-3 Tiny \citep{amazon2026chronos3tiny}, TimeH2O Tiny \citep{h2o2026timeh2o}, Moirai~2 Small \citep{liu2025moirai2}, the pretrained TTM-R3 \citep{ibm2026ttmr3} and TinyCast \citep{steinhauser2026tinycast}.

\begin{figure}[!t]
\centering
\includegraphics[width=\columnwidth]{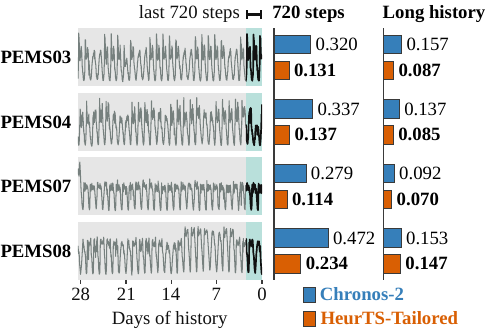}
\caption{Effect of a long history on the four PEMS datasets of road traffic. The curves show the last four weeks in the training part of the first sensor. The last 720 steps cover two and a half of these days. The bars give the mean squared error with 720 steps and with the longest history that each method can read, which is 8,192 steps for Chronos-2 and all past values for HeurTS-Tailored. Lower is better.}
\label{fig:longhist}
\end{figure}

\paragraph{Data access.} Trained models and tailored programs both use the part of a dataset that lies before its test period. A trained model fits its weights to this part, whereas the LLM reads it together with a description of the dataset before it writes the program. The program also uses the dates and, where there is one, the almanac. In contrast, the pretrained models and HeurTS-General see only the history that they receive with each forecast.

\paragraph{Contamination check.} The standard datasets and GIFT-Eval have been public for years. Both LLMs can recite some values from the start of the standard files, and Claude Opus~5.6 recognises each of these datasets even without a name. In the test periods of the standard datasets, however, they are right about as often as by chance. Weather is the exception, since both roughly remember the test period. We therefore scored the same Weather programs on new measurements from the same station, and their lead over Chronos-2 is about as large as before. The main results also hardly change without Weather (Appendix~\ref{app:know}).

For the recent sources, the documented knowledge of gpt-6.3-astra ends on 18~May 2026 and that of Claude Opus~5.6 in October 2026. The tailored programs for these sources were written at the end of December 2026 from the values up to 31~October. We then replay the eight weeks in between, and each forecast uses only values that were recorded before it starts.

\section{Results}
\label{sec:results}

\subsection{Comparison with Trained Models}
\label{sec:res-trained}

\begin{figure}[t]
\centering
\includegraphics[width=\columnwidth]{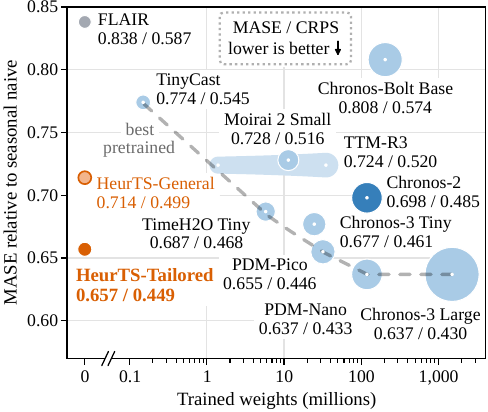}
\caption{Comparison with selected models on GIFT-Eval. HeurTS-Tailored has no trained weights and is more accurate than all selected models except PDM-Pico, PDM-Nano and Chronos-3 Large. MASE and CRPS are divided by those of a forecast that repeats the last season, and the scores of the other models are the official ones. The dashed line connects the most accurate pretrained models up to each size on the leaderboard, including some that are not shown. It leaves out models without a published size or with a reported leak of test data. Agentic systems are not shown. Larger discs mean more weights. TTM-R3 is a span because it combines models with 1.4 to 35 million parameters.}
\label{fig:gift}
\end{figure}

The tailored programs are more accurate on average than each of the thirteen models that were trained on the same data (Table~\ref{tab:trained}). Their squared error is 9.0\% lower than that of AsyTO, the best of these models. For the programs of gpt-6.3-astra alone the difference is 9.5\%, and for those of Claude Opus~5.6 alone it is 5.5\%. The average of both is level with the best trained models on ETTm2 and more accurate than all of them on the other six datasets. Its mean absolute error is also lower than that of every trained model (Table~\ref{tab:trainedmae} in Appendix~\ref{app:results}).

\begin{figure*}[t]
\centering
\includegraphics[width=\textwidth]{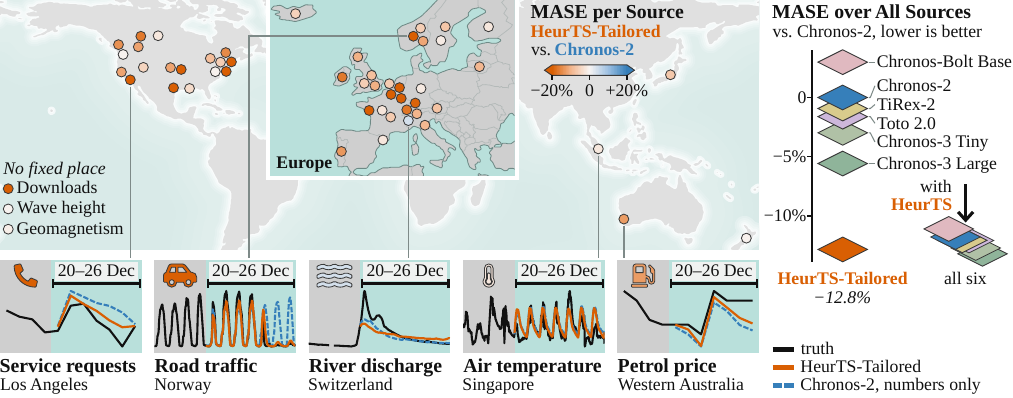}
\caption{On fifty-four public sources recorded after the knowledge cutoff of both LLMs, HeurTS-Tailored has a lower average MASE than six pretrained models that see the history alone, and its programs make all six more accurate. Each dot is one source and each plate is the average of one model. The plates on the lower right add the almanac and those programs of Claude Opus~5.6 that use the model. Table~\ref{tab:newci} gives the gain from the programs alone. The panels show the first series of five sources in the last week of the test, forecast by programs that were written from values up to 31 October.}
\label{fig:sources}
\end{figure*}

HeurTS-General uses the same code for all seven datasets. Its average error is about the same as that of PatchTST, which is trained on each dataset, and 1.7\% above that of AsyTO.

\subsection{Comparison with Pretrained Models}
\label{sec:res-chronos}

Chronos-2 is a pretrained model with 119~million parameters. When it and the programs read the same 720 values, the tailored programs are more accurate on each of the eleven standard datasets, and on average their squared error is 33.3\% lower and their mean absolute error 18.2\% lower. The gain is largest on the four PEMS datasets, where 720 values cover two and a half days of traffic (Figure~\ref{fig:longhist}). The program also contains the rest of the week, because the LLM has read the earlier weeks and written their shape into the code.

Chronos-2 accepts up to 8{,}192 values, which show it whole weeks of traffic, and its error over the eleven datasets falls by 33.1\% with them. We compare it with the programs that read the whole past. We added this comparison later, and we changed its setting after earlier tests. Each LLM then revised its programs once without seeing a test score (Appendix~\ref{app:tests}). The programs are again more accurate than Chronos-2 on each of the eleven datasets. On average, their squared error is 18.0\% lower, which is significant, and their mean absolute error is 10.2\% lower. However, a large part of this lead comes from the starting point, since HeurTS-General with the almanac and a long history is already 12.6\% more accurate than Chronos-2 and the tailored programs are a further 6.2\% more accurate. When Chronos-2 also receives the almanac, their lead is 13.7\%.

On the seven additional datasets, the error of the tailored programs is 10.1\% lower than that of Chronos-2 with 720 values and 10.6\% lower with long histories. The mean absolute error is about 3\% lower in both cases, which is not significant. In squared error, Chronos-2 is more accurate only on the cloud servers (Table~\ref{tab:oldtl} in Appendix~\ref{app:results}).

On GIFT-Eval, the LLMs read the past of each dataset before they write its programs, whereas the pretrained models receive only the history of each forecast. On the other hand, HeurTS-Tailored forecasts one series at a time, whereas the official entry of Chronos-2 forecasts many series of a dataset together. The errors of HeurTS-Tailored are 5.9\% lower than those of Chronos-2 in MASE and 7.6\% lower in CRPS (Figure~\ref{fig:gift}). HeurTS-General comes close to Chronos-2, with errors that are 2.3\% and 2.8\% higher, and it is far ahead of FLAIR, which also needs no pretraining. HeurTS-Tailored is also more accurate than the other selected models, except for PDM-Pico, PDM-Nano \citep{flashmind2026pdm} and Chronos-3 Large, which have between 32~million and 1.5~billion parameters.

\subsection{Results after the Knowledge Cutoff}
\label{sec:res-new}

The tailored programs stay ahead on values recorded after the knowledge cutoff of both LLMs (Figure~\ref{fig:sources}). On the fifty-four recent sources, their errors are 12.8\% lower than those of Chronos-2 in MASE and 15.2\% lower in CRPS. They are also lower than those of the five other pretrained models, of which Chronos-3 Large is the strongest.

Since any forecaster can use an almanac, we give the same almanac to every pretrained model to isolate the gain from the tailored programs. The average of the programs by both LLMs remains more accurate than each of the six (Table~\ref{tab:newci} in Appendix~\ref{app:results}). Chronos-3 Large comes closest, with a difference of 1.6\% in MASE and 2.1\% in CRPS. This difference is significant over all sources, but not over the last twenty-four alone and not without the week of Christmas (Appendix~\ref{app:tests}). We therefore regard the two as about equally accurate.

The programs stay unchanged for all eight weeks. Their lead over HeurTS-General with the almanac is about as large in the last four weeks as in the first four (3.5\% and 3.7\% in MASE).

\looseness=1 Fine-tuning is the usual way to teach a pretrained model about a source. We fine-tuned Chronos-2 on the values that the LLMs had read, and used the result where it forecast earlier weeks better than the original model, which is the case for six sources. For the other sources we kept the original model, and over all fifty-four sources this forecaster is slightly less accurate than the original. The tailored programs have a MASE that is 14.6\% lower than that of this forecaster, or 7.5\% lower when it also has the almanac. One reason may be that a source offers little to train on, whereas an LLM can add prior knowledge about such series.

\subsection{Correction of Pretrained Models}
\label{sec:res-plug}

A tailored program $T_d[F]$ uses the forecaster $F$ only through one function (Equation~\ref{eq:tailored}). We replace HeurTS-General in this function by a pretrained model and leave the rest of the code as it is. The forecasts of some programs do not depend on $F$, so we leave these programs out of the comparison (Appendix~\ref{app:tests}). On the recent sources, 52 of the 54 programs of Claude Opus~5.6 use $F$, and they lower the MASE and CRPS of all six models by 2.1\% to 9.1\%, compared with the same models with the almanac (Table~\ref{tab:newci}). This suggests that the knowledge in the programs also helps models that learned from far more series.

On GIFT-Eval and on long horizons, we compare with the pretrained models alone, which have no almanac. On GIFT-Eval they forecast one series at a time, as our programs do. The programs by Claude Opus~5.6 lower the MASE of Chronos-2 by 3.8\% on the 90~tasks where they use it. For Chronos-3 Large we average the programs of both LLMs, and on the 70~tasks where both use it, its MASE falls by 3.0\% and its CRPS by 3.9\%. On long horizons, the average of the two programs that read the whole past lowers the squared error of Chronos-2 with its longest history by 10.0\% on the eight standard datasets where both programs use it. With HeurTS-General inside, the difference on these datasets is 9.9\%, so the choice of $F$ matters little there. Users of a pretrained model can thus keep it and add a short program.

\subsection{Ablation Study}
\label{sec:res-steps}

\begin{figure}[t]
\centering
\includegraphics[width=\columnwidth]{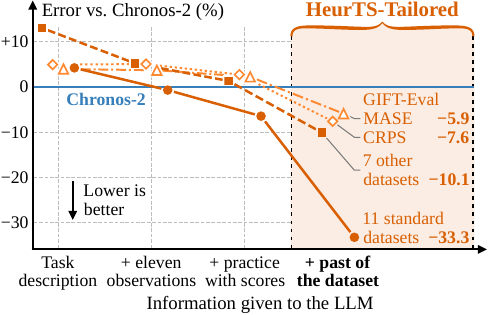}
\caption{Ablation of the information given to the LLM. After reading the past of the dataset, its programs are on average more accurate than Chronos-2 in every test. The first two steps show the averaged forecast of eight programs that gpt-6.3-astra wrote without access to data or scores, the third is HeurTS-General, and the fourth is HeurTS-Tailored. The programs of the last step also use the almanac. Histories on long horizons have 720 values.}
\label{fig:steps}
\end{figure}

Figure~\ref{fig:steps} shows the error after each step. With only a general description of the task, which covers all kinds of series, the programs of the LLM are less accurate than Chronos-2. The eleven observations lower their squared error by 5.6\% on average over all eighteen datasets with long horizons, although the LLM has still seen neither data nor scores. However, they change little on GIFT-Eval, and on long horizons a description that is written for this case alone helps even more, without the observations (Appendix~\ref{app:tests}). Both LLMs then revise such programs on practice series with scores, and HeurTS-General, which combines the results, is more accurate again. The largest step comes last, when each LLM reads the past of a dataset and writes a program for this dataset alone. The almanac, which these programs also use, explains only a small part of it (Appendix~\ref{app:tests}).

To test the role of the description of a source, we removed the description and the almanac and let Claude Opus~5.6 write its programs for the recent sources again. The new programs are 10.4\% better than Chronos-2 in MASE, compared with 12.4\% for the programs that it wrote with both. Most of the gain thus remains without the description and the almanac (Appendix~\ref{app:know}).

An LLM could also state the forecasts itself. We asked Claude Opus~5.6 to do this every week for eighteen sources with daily values, and its forecasts do not differ significantly in accuracy from those of HeurTS-Tailored (Appendix~\ref{app:tests}). However, a program makes its next forecast without a new call to the LLM.

\subsection{Interpretability Analysis}
\label{sec:know}

\paragraph{Dissection of a program.} Since a program is source code, we can take it apart and measure what each part contributes. We do this for the program that Claude Opus~5.6 wrote for the freeway dataset PEMS03 (Appendix~\ref{app:examples}). It writes the traffic at a station as the daily curve for this kind of day, times the level of the station, times the deviation of the station from the curve. The curves for a working day, a Friday, a Saturday and a Sunday are drawn through 27 rounded values that the LLM read from the average curves of the history. The level and the deviation are computed from the last two and a half days.

\begin{table}[t]
\centering
\footnotesize
\setlength{\tabcolsep}{2.4pt}\aboverulesep=0pt\belowrulesep=0pt\renewcommand{\arraystretch}{.72}\setlength{\extrarowheight}{5.2pt}
\caption{Dissection of one program for the freeway dataset PEMS03. The upper part removes or replaces one part of the program at a time, and the lower part lists other forecasters. The change is relative to the full program. Lower is better. The bars start at zero.}
\label{tab:dissect}
\begin{tabular}{p{\dimexpr\linewidth-.66in-.4in-6\tabcolsep\relax}p{.66in}>{\raggedleft\arraybackslash}p{.4in}}
\toprule
\rowcolor{tabHead}\textbf{Forecaster} & \textbf{MSE}$\downarrow$ & \textbf{Change} \\
\midrule
\rowcolor{apC}\textbf{Full program} & 0.135\hspace{4pt}\textcolor{barC}{\rule[-.6pt]{8.4pt}{6.2pt}} & -- \\
\rowcolor{apA}Weekends treated as working days & 0.261\hspace{4pt}\textcolor{barA}{\rule[-.6pt]{16.3pt}{6.2pt}} & $+$93\% \\
No deviation of the station & 0.218\hspace{4pt}\textcolor{barA}{\rule[-.6pt]{13.6pt}{6.2pt}} & $+$61\% \\
\rowcolor{apA}No holidays & 0.169\hspace{4pt}\textcolor{barA}{\rule[-.6pt]{10.6pt}{6.2pt}} & $+$25\% \\
Fridays treated as other working days & 0.139\hspace{4pt}\textcolor{barA}{\rule[-.6pt]{8.7pt}{6.2pt}} & $+$2\% \\
\rowcolor{apA}1{,}152 averages instead of 27 values & 0.139\hspace{4pt}\textcolor{barA}{\rule[-.6pt]{8.7pt}{6.2pt}} & $+$2\% \\
\midrule
Same time on the previous day & 0.300\hspace{4pt}\textcolor{barA}{\rule[-.6pt]{18.8pt}{6.2pt}} & $+$121\% \\
\rowcolor{apA}Linear regression & 0.158\hspace{4pt}\textcolor{barA}{\rule[-.6pt]{9.9pt}{6.2pt}} & $+$17\% \\
\rowcolor{apB}Chronos-2 & 0.320\hspace{4pt}\textcolor{barB}{\rule[-.6pt]{20.0pt}{6.2pt}} & $+$137\% \\
\bottomrule
\end{tabular}
\end{table}

The most valuable rule is that a weekend differs from a working day (Table~\ref{tab:dissect}). Without it the error almost doubles, because two and a half days of history often lack the kind of day that comes next. The 27 values are also accurate. On average they differ by about 5\% from those in the test period, and replacing them by 1{,}152 averages of the ten weeks that the LLM had read makes the program slightly less accurate. A few numbers thus seem to be enough to describe the daily rhythm that the 358 stations share.

\paragraph{Relation to classical models.} The parts of this program are classical, since it multiplies seasonal factors and models the deviation by Gaussian process regression, so its accuracy does not come from a new class of models. Even a linear regression with half a million fitted weights is more accurate on this dataset than Chronos-2. The program is more accurate than this regression here, whereas on the three other PEMS datasets the regression is ahead until the programs read the whole past (Table~\ref{tab:oldtl}). Over the eleven standard datasets, the errors of HeurTS-Tailored and of the regression are 33.3\% and 29.8\% lower than that of Chronos-2. Both have learned from many weeks what a short history cannot show, such as the ratio of a Saturday to a working day, and the program states it in a form that a person can read. This suggests that a forecaster benefits from classical parts when it also knows when each part applies.

Such a program does not have to be long. In a separate test, gpt-6.3-astra wrote four general programs for each of several size limits. On the eleven standard datasets, their average squared error is 32.2\% above that of Chronos-2 with a limit of 1~KB, 1.8\% above it with 8~KB and 1.7\% above it with 20~KB.

\paragraph{Rules that both LLMs use.} The two LLMs received the same instructions and the same starting point, but they did not see each other's work. On the fifty-four recent sources, we compare how their programs change the forecasts of this starting point. The changes are positively correlated on every source, with an average correlation of 0.69. Between a program and a pretrained model with the almanac, this correlation is 0.24.

The reports of the LLMs show what these changes have in common (Appendix~\ref{app:interp}). The most frequent one concerns how long an unusual level lasts, which both programs change on 35 of the sources. Others separate working days from weekends (22 sources), follow the slow change of the season (18) or adjust holidays (17).

\paragraph{Return to the usual level.} This change can be measured in the forecasts themselves. On the recent sources, we take the deviation of the last week from the average of up to eight weeks before it, remove the part that all series of a source share, and ask how much remains in the next seven days. In the data, the median over the sources is 46\%. The starting point keeps 68\% of the deviation, and with the almanac Chronos-2 keeps 66\% and Chronos-3 Large 61\%. By this measure, they carry the last week too far into the future. The programs of gpt-6.3-astra and Claude Opus~5.6 are closer to the data with 50\% and 55\%, and on 44 of the 53 sources with enough forecasts both let the deviation fade faster than the starting point. If we keep the part that the series share, all values are closer together (Appendix~\ref{app:interp}).

The same mistake explains a part of the errors on long horizons. On practice series with long horizons, 13\% of the deviation of the last day remains in steps 337 to 720, but the first programs, which the LLM wrote without the observations, still keep 56\%. The observation on steps far ahead corrects this mistake, and it alone is enough for the gain that all eleven observations bring on long horizons (Appendix~\ref{app:tests}).

Other rules are specific to one source. At many petrol stations around Perth in Australia, for example, the price jumps on Wednesdays and falls a little on each of the following days, whereas stations in the country often keep one price for a week. In the Traffic dataset, the timestamps ignore daylight saving time but commuters follow it, so the tailored program moves the morning rush hour by one hour in spring and autumn.

\section{Conclusion}
\label{sec:conclusion}

We asked whether an LLM can write down its knowledge of time series as a program that competes with neural networks. This is possible when the LLM reads the earlier part of the dataset, and observations about real series help when it has to write one program for all kinds of series. On seven standard datasets, the average of the programs by two LLMs is more accurate than thirteen models trained on the same data, although they contain no trained weights. On data recorded after the knowledge cutoff, the programs are also more accurate than six pretrained models, and they improve each of these models when they correct its forecasts.

HeurTS is most useful where a source follows habits that people can describe, such as working weeks, holidays or price cycles. Elsewhere, the general program can be the better choice, as on French diesel prices, on city service requests in Austin and on several datasets that monitor computer servers (Figures~\ref{fig:sourcelist} and~\ref{fig:giftlist}). Since the knowledge of a program is written in its source code, a person can read and correct it, and rules that two LLMs use without seeing each other's work may also guide the design of other forecasters. In this version, one LLM proposes and revises a program within a single session. Separate agents that propose, review and remember rules across datasets are a natural next step.

\section*{Impact Statement}
HeurTS makes accurate forecasting available to people who cannot train or run a large neural network, because its programs run on a CPU and need no training. The rules of a program can be read, so an expert can check them before a forecast is used in energy, transport or public services. A readable rule can still be wrong or out of date. Programs that support important decisions should therefore be reviewed by people and compared with new data regularly.

\section*{AI Disclosure Statement}
LLMs are the object of this study, and they wrote the forecasting programs. We also used LLMs as tools in the experiments, the figures and the writing. The authors directed the work and take full responsibility for the paper.

\setlength{\bibsep}{1pt plus .5pt}
\bibliographystyle{icml2027}
\bibliography{refs}

\newpage
\appendix
\onecolumn
\raggedbottom
\makeatletter\setlength{\@fptop}{0pt}\setlength{\@fpsep}{9pt}\setlength{\@fpbot}{0pt plus 1fil}\makeatother
\section{Example of a Writing Session}
\label{app:session}

\begin{figure}[!ht]
\centering
\includegraphics[width=\textwidth]{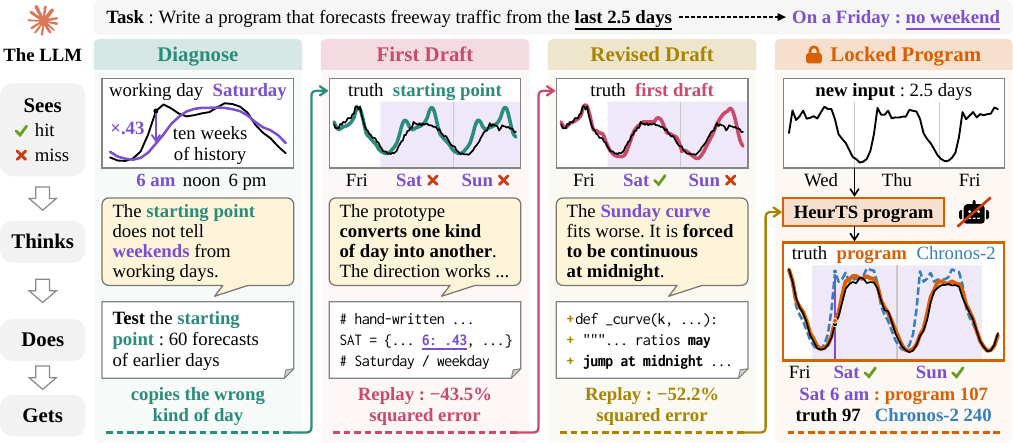}
\caption{Writing session of Claude Opus 5.6 for freeway traffic (vehicles per five minutes), shortened from a real session of 14 minutes. Replay forecasts earlier days again, and its score is the change in squared error against the starting point. On a later weekend the locked program works without the LLM, whereas Chronos-2, which sees only the numbers, repeats the morning rush hour. The numbers at the bottom right are means between 6 and 7 in the morning. We drew the curves after the session. The starting point and the first draft are shown on one of the 110 forecasts of the replay tool, and the gain in the last panel is larger than the average on PEMS03.}
\label{fig:session}
\end{figure}

Figure~\ref{fig:session} follows one session, in which Claude Opus~5.6 writes the program for a freeway dataset. The LLM notices that the starting point does not tell weekends from working days. It writes a table with the ratio of Saturday traffic to the traffic of a working day at eight times of the day, and tests this draft on earlier days. However, Sunday fits worse, and the LLM finds the reason in its own code, which forces the curve of a Sunday to be continuous at midnight. The revised program has a lower error and is locked.

\section{Full List of Observations}
\label{app:obs}

Table~\ref{tab:obsall} lists all observations in a short form. The full text has about 2{,}700 words. For each observation it also describes the usual mistake, a formula or a procedure for the remedy, and the cases in which the remedy should not be used.

\begin{table}[!htbp]
\centering
\caption{All eleven observations that the LLM makes about real series, in short form, with a remedy for each. Black is the history, teal a forecast with the usual mistake, and orange the remedy. The curves are sketches.}
\label{tab:obsall}
\includegraphics[width=\textwidth]{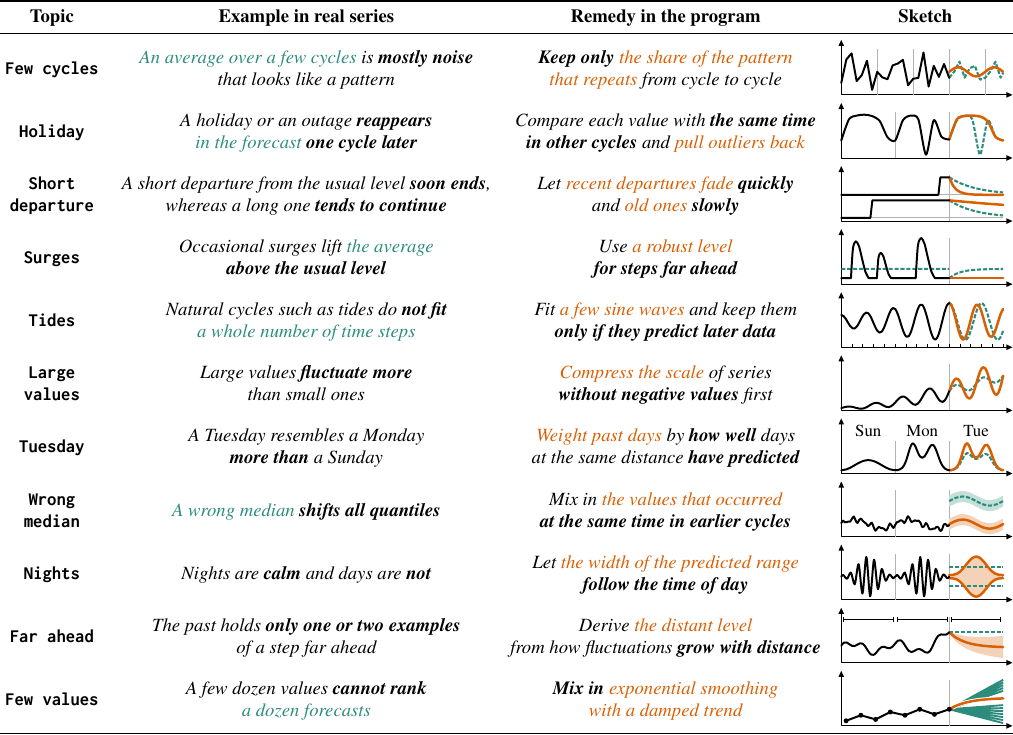}
\end{table}

\begin{figure}[!htbp]
\centering
\includegraphics[width=\textwidth]{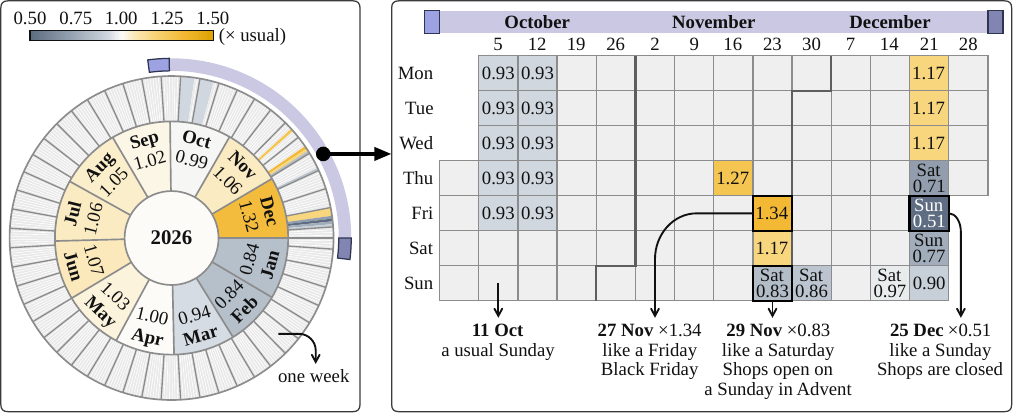}
\caption{Almanac for the pedestrians on the central part of the Bahnhofstrasse in Zurich, written by gpt-6.3-astra without any data. The inner ring shows how high each month usually is. The outer ring and the calendar show the special days from 1 October to 27 December in colour. The numbers and colours compare each day with the usual count of that weekday, or of the weekday named in the cell, so Sat 0.83 means 0.83 times a usual Saturday. This is a single almanac, whereas Figure~\ref{fig:almanac} combines eight.}
\label{fig:almanacpage}
\end{figure}

Figure~\ref{fig:almanacpage} shows one almanac (Section~\ref{sec:almanac}).

\section{Prompt for Tailored Programs}
\label{app:brief}

\begin{figure}[!htbp]
\centering
\includegraphics[width=\textwidth]{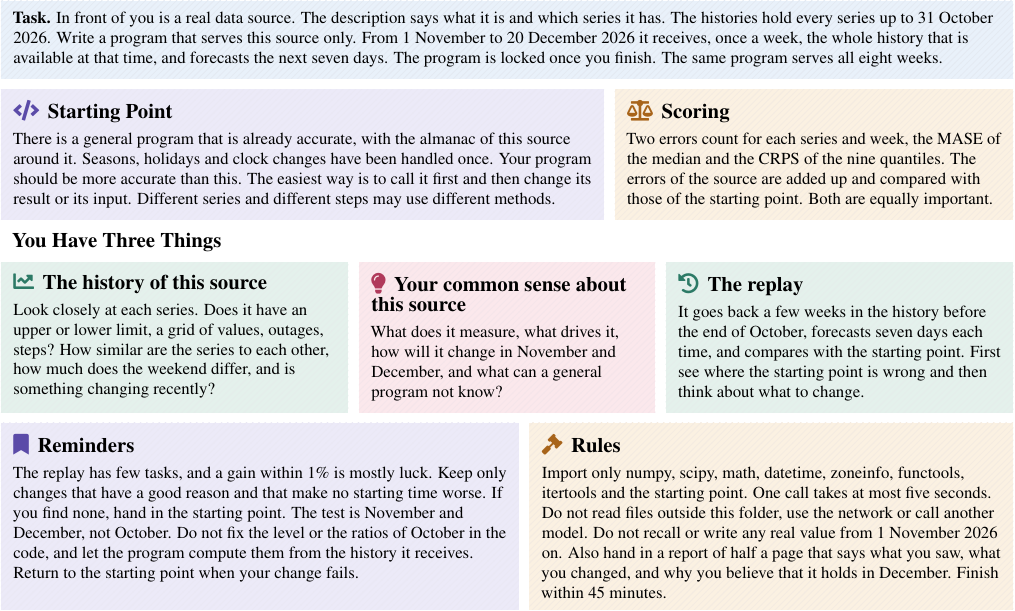}
\caption{Prompt for a tailored program on a recent source, translated from Chinese and slightly shortened.}
\label{fig:prompt}
\end{figure}

For each recent source, the LLM receives the text in Figure~\ref{fig:prompt} together with the description of the source, the histories, the starting point and the tool that replays earlier weeks. The text calls the general program with the almanac around it the starting point.

\noindent The text for the older benchmarks is similar. It lets the LLM summarise the history in a few numbers, such as the level of a Saturday relative to a working day. It asks for at most thirty such numbers in a program and rules out coefficients from a regression or another fitted model.

\FloatBarrier
\section{Experimental Details}
\label{app:tests}

\begin{figure}[!htbp]
\centering
\includegraphics[width=\textwidth]{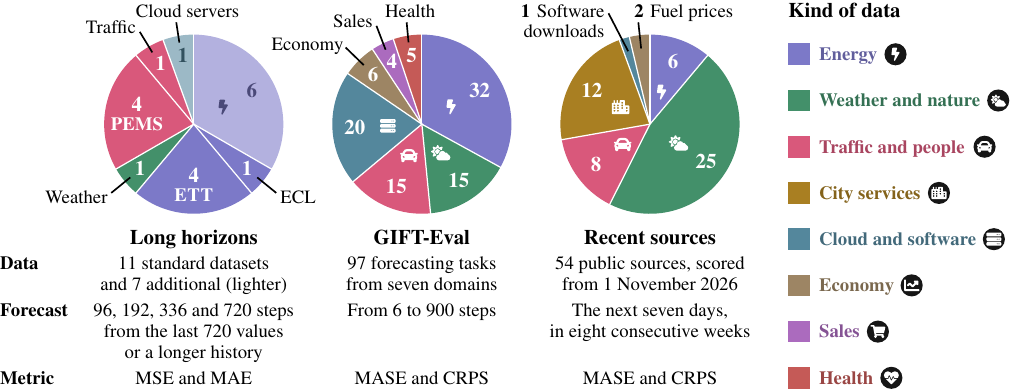}
\caption{Overview of the three tests, with the number of datasets, tasks or sources of each kind of data. ETT is about electricity transformers, ECL about electricity use, Traffic about road occupancy and PEMS about cars on freeways. The additional datasets cover electricity use and cloud servers. Lower is better for all metrics.}
\label{fig:tests}
\end{figure}

Figure~\ref{fig:tests} summarises the three tests.

\paragraph{The general program.} It consists of 46 source files with 328~KB in total and needs 0.4 to 3.3~seconds of CPU time per forecast. Two LLMs developed it on practice series, where they saw the errors of each version. In two of its components, an automatic search with several hundred trials on these series set about thirty constants. With default values for about twenty of them, the errors on 216~forecasts from the recent sources change by less than 0.1\%. A few other constants are rounded statistics of the practice series.

\paragraph{Practice series.} The practice series include twelve public sources with values from November and December 2026. We had first used these sources as a test, where eight early programs had errors 6.1\% (MASE) and 7.3\% (CRPS) above those of Chronos-2. We then turned them into practice series and also chose the settings and the instructions of the almanac on them. None of them is among the fifty-four sources of the test. However, a few practice series overlap with the tests. These are two of the 24~household series in one of the additional datasets, four of the 48{,}000 monthly series of GIFT-Eval, earlier parts of some air quality series, and the national electricity loads of Portugal and Norway, which nearly equal totals in two of the recent sources. The LLMs did not see the practice series when they wrote the tailored programs.

\paragraph{Versions on the same tests.} We scored several versions on the long horizons and on GIFT-Eval, and we knew the earlier scores when we developed the later versions. Table~\ref{tab:versions} lists them in order. HeurTS-General was chosen by its accuracy on the practice series before its own test. A later version with thirteen changes was not more accurate on these tests, so we kept the earlier one. We also scored about one hundred further programs as controls, for example from other LLMs or with limits on their size. None of them is part of HeurTS.

\begin{table}[!htbp]
\centering
\footnotesize
\setlength{\tabcolsep}{3pt}\aboverulesep=0pt\belowrulesep=0pt\renewcommand{\arraystretch}{.72}\setlength{\extrarowheight}{4.44pt}
\caption{Versions that we scored on the same tests, in the order of their development. The numbers are differences in error from Chronos-2 in percent, and lower is better. Long horizons are the eleven standard and the seven additional datasets. The versions in bold are those of the main results.}
\label{tab:versions}
\begin{tabular}{p{\dimexpr\textwidth-4\dimexpr.6in\relax-10\tabcolsep\relax}*{4}{>{\centering\arraybackslash}p{.6in}}}
\toprule
\rowcolor{apHead} & \multicolumn{2}{c}{\textbf{Long horizons, MSE}} & \multicolumn{2}{c}{\textbf{GIFT-Eval}} \\
\rowcolor{apHead}\textbf{Version} & Eleven & Seven & MASE & CRPS \\
\midrule
\rowcolor{apA}Eight programs, description for long horizons & $-$6.8 & $+$1.3 & -- & -- \\
Eight programs, general description & $+$4.3 & $+$13.1 & $+$4.0 & $+$5.0 \\
\rowcolor{apA}Eight programs, general description and observations & $-$0.7 & $+$5.2 & $+$3.7 & $+$5.1 \\
General program, first version & $-$5.9 & $+$2.2 & $+$3.3 & $+$4.3 \\
\rowcolor{apC}\textbf{HeurTS-General} & $-$6.4 & $+$1.4 & $+$2.3 & $+$2.8 \\
HeurTS-General with the almanac, after the correction of its code & $-$8.0 & $-$1.6 & $+$0.5 & $+$0.9 \\
\rowcolor{apA}HeurTS-General with thirteen further changes, not used & $-$6.5 & $+$2.2 & $+$2.4 & $+$2.8 \\
Tailored programs by Claude Opus 5.6 & $-$29.3 & $-$9.2 & $-$4.1 & $-$4.1 \\
\rowcolor{apA}Tailored programs by gpt-6.3-astra & $-$32.9 & $-$8.0 & $-$6.2 & $-$9.4 \\
\rowcolor{apC}\textbf{HeurTS-Tailored}, average of both & $-$33.3 & $-$10.1 & $-$5.9 & $-$7.6 \\
\midrule
\rowcolor{apBand}\multicolumn{5}{l}{\textbf{\textit{Long history, against Chronos-2 with 8,192 values}}} \\
\rowcolor{apA}Tailored programs by gpt-6.3-astra, past ends at the start of the test & $-$12.3 & $-$7.7 & -- & -- \\
HeurTS-General with the almanac and 8,192 values & $-$12.6 & $-$1.1 & -- & -- \\
\rowcolor{apA}HeurTS-Tailored with the past up to each day & $-$16.7 & $-$9.6 & -- & -- \\
\rowcolor{apC}\textbf{HeurTS-Tailored} after one revision & $-$18.0 & $-$10.6 & -- & -- \\
\bottomrule
\end{tabular}
\end{table}

\paragraph{Long horizons.} Four of the eleven standard datasets, ETTh1, ETTh2, ETTm1 and ETTm2, come from the public collection that accompanies the study of \citet{zhou2021informer}. We use Weather, ECL and Traffic as prepared by \citet{wu2021autoformer}, and the road traffic data PEMS03, PEMS04, PEMS07 and PEMS08 that \citet{liu2022scinet} also use. They keep their usual test periods and are normalised with the statistics of the training period. On the larger datasets we score an evenly spaced part of the starting times. It is every fourth one for ETTm1 and ETTm2, every eighth for Weather, every 25th for ECL and Traffic and every 49th for the PEMS datasets. This changes the error of the linear model described below by less than 0.3\% on the seven datasets of Table~\ref{tab:trained} and by less than 1\% on the PEMS datasets. From each of the additional datasets we use at most 24~randomly chosen series and at most their last 20{,}000 values, normalised with the statistics of the first half, and we score 200 evenly spaced starting times. The squared error is smallest for the mean of a distribution, so our point forecast is the average of the nine quantiles, which approximates it. For Chronos-2 we compute four point forecasts, namely its median and three averages of its quantiles, and compare with the best of them on each dataset, which favours Chronos-2. With the almanac, we use the average of its nine quantiles, as for our programs. The additional datasets come from the public pretraining collection of GIFT-Eval \citep{aksu2024gift}. We left out an eighth one, the grid load of Spain, because day and month are exchanged in a part of its public dates, so a history can contain values from the forecast period. With this dataset, the lead of our programs would be larger. In the test period of Weather, the times that the programs receive are 80~minutes too early because of a gap in the file.

\paragraph{Linear model.} We also trained a linear model on each of the eleven standard datasets. It maps the last 720 values to the next 720 and is fitted by ridge regression on the training period, with one set of weights for all series of a dataset. One version works on the values themselves, and a second one on their differences from the average week of each series in the training period. We use the version with the lower error on the validation period, which is the second one for ETTm1, ECL and the PEMS datasets. Table~\ref{tab:oldtl} lists its errors.

\paragraph{Almanacs.} Every forecast with an almanac combines eight almanacs that gpt-6.3-astra wrote separately from the same description. The code shrinks the effects in each almanac by the confidence that the LLM states and then averages them, for the factors on a logarithmic scale. It scales the effects of special days by a number between zero and two, which it estimates from the response of the series to earlier special days. For the subway at Christmas this number is 1.4. The starting point includes an almanac on all datasets with long horizons except the cloud servers. On GIFT-Eval it includes one for twelve of the 28 datasets, whose place and dates are known. On these older benchmarks the almanac alone changes little. It lowers each of the four average errors of HeurTS-General in Figure~\ref{fig:steps} by less than 3\%. However, this holds for a corrected version of the almanac code. In our first run on these benchmarks, one line failed on series that are zero most of the time, and the average errors rose sharply on GIFT-Eval and on ECL. We corrected the line after we had seen these scores, and all results on these benchmarks use the corrected code. On the seven datasets of Table~\ref{tab:trained}, HeurTS-General with the almanac has a squared error that is 0.6\% lower than that of AsyTO, compared with 9.0\% for HeurTS-Tailored.

\paragraph{Long histories.} We added this comparison after we had seen the results with 720 values, and we changed its setting twice after a test. In the first setting, the past that a program can read ended at the start of the test, and the general program inside read 720~values. With programs by gpt-6.3-astra, the squared error on the eleven standard datasets was 12.3\% lower than that of Chronos-2 with its long history. We then updated the past once per day and, after a test on the four PEMS datasets, let the general program inside read the last 8{,}192 values, as Chronos-2 does. With programs by both LLMs, the difference was 16.7\%. Finally, each LLM revised its programs once for the stronger starting point. It was told about the change and saw no test score. We had decided beforehand to keep the revision for all datasets if it lowered the average error on the eleven standard datasets. It lowered this error by 1.5\%, which is not significant, and led to the difference of 18.0\%. The LLMs wrote all versions with the same data. The programs of one LLM alone are also more accurate than Chronos-2 there, by 17.5\% on average for gpt-6.3-astra and by 13.0\% for Claude Opus~5.6, although the second difference is not significant. The task allows a program to compute small regressions with at most twenty coefficients each when it runs, but no larger fitted model. Some sensors in the public PEMS files repeat exactly the same week, which concerns 6\% to 21\% of the sensors in a dataset. Without them and a few such series in ECL and Traffic, the average error over the eleven datasets is 17.9\% lower than that of Chronos-2, which is almost the same as with them.

\paragraph{Effect of the observations.} The comparison in Section~\ref{sec:res-steps} is an average over the eleven standard and the seven additional datasets. The task description with the observations also allows slightly longer programs and more time, and it mentions long horizons. Eight further programs, written from this description without the observations, differ from the first eight by less than 0.1\%. With this description, the gain therefore comes from the observations. A single observation, the one on steps far ahead (Table~\ref{tab:obsall}), is enough for this gain. When fixed code applies this observation to the forecasts, programs written without the observations become as accurate as those written with them. For Claude Opus~5.6, however, the observations lower the error of a single program on long horizons by only 0.8\%.

A description for long horizons alone also leads to accurate programs. Eight programs that gpt-6.3-astra wrote from such a description, without observations, data or scores, have a squared error 3.7\% lower than that of Chronos-2 on the eighteen datasets, about the same as HeurTS-General. They return no quantiles and are not made for other tasks.

\paragraph{GIFT-Eval.} We follow the protocol of the benchmark. Its 97 tasks are combinations of a dataset, a sampling interval and a horizon. Each forecast receives at most the last 8{,}192 values. Each LLM wrote 55~tailored programs, one per dataset and sampling interval. It read at most 80~series of a dataset, spread evenly over the collection, and at most the last 40{,}000 values of each before the test. Scores are divided by those of the seasonal naive forecast, which repeats the last season. Two entries in Figure~\ref{fig:gift} need a remark. The entry of the pretrained TTM-R3 combines several models with 1.4~to 35~million parameters, and the benchmark notes that Chronos-Bolt may have seen a part of the test data in training. The official entry of Chronos-2 shares information between the series of a dataset, whereas our programs receive one series at a time. Chronos-3 Large scores 0.637 in MASE and 0.430 in CRPS in its official entry, which also forecasts many series together. With one series at a time it scores 0.680 and 0.454, and with the tailored programs of both LLMs around it 0.657 and 0.440. On 27 of the 97 tasks, however, at least one of the two programs does not use its forecast. On the other 70~tasks, the gains in Section~\ref{sec:res-plug} are significant in both metrics, also when the tasks of each dataset are grouped.

\paragraph{Recent sources.} We collected 54 public sources by fixed rules and put them in a random order. We scored programs by gpt-6.3-astra on the first sixteen and then added fourteen, as planned for the case of a clear gain. The programs of Claude Opus~5.6 and the average of both LLMs were added after the first sixteen scores. After we had seen these results, we also tested the remaining twenty-four, with the average as the main result and a procedure that was fixed before their programs were written. The comparison therefore covers every source of the collection. Against the general program with the almanac, the errors of the tailored programs are 4.1\% (MASE) and 4.5\% (CRPS) lower on the first thirty sources, and 3.4\% and 4.1\% lower on the last twenty-four. Against Chronos-3 Large with the almanac, they are 0.7\% and 1.4\% lower on the last twenty-four, and 1.0\% and 1.4\% lower on all sources without the week of Christmas. None of these four differences is significant. There are eight starting times, one per week, from 1~November to 20~December 2026. Histories begin on 1~October for hourly and finer data and on 1~July for daily data, so no forecaster sees an earlier Christmas. We downloaded the values on 29~December 2026. Some of them may have been published later than their time stamps or revised since. We kept the weeks in which less than 10\% of the values of a series are missing, which gives 7{,}056 forecasts for 899~series. Every program was fixed before it was scored. We ran the first sixteen programs of gpt-6.3-astra a second time to store their forecasts, with the same scores, and each source counts once. The same programs corrected the forecasts of the pretrained models after this. The general program was also tested on all 54 sources and on ten sources of an earlier collection. On these 64 sources together, its errors without the almanac are 1.7\% (MASE) and 2.0\% (CRPS) lower than those of Chronos-2, and with the almanac they are 8.3\% and 10.5\% lower. Chronos-2 has no almanac in either comparison.

\paragraph{Pretrained models on the recent sources.} All six models forecast one series at a time from the numbers alone, as our programs do. Toto~2.0 reads the last 4{,}096 values, and for TiRex-2 we use the checkpoint TiRex-2-gifteval-zs. Chronos-2 and Chronos-3 can also forecast related series together. In a check on the 23~sources with daily values, this lowered their MASE by 0.5\% to 1.3\%. Chronos-2, Chronos-3 and TiRex-2 accept future covariates, and Chronos-3 can read text. On 27~sources, we gave the almanac to Chronos-2 as a covariate and to Chronos-3 Large as text. Both ways helped less than the almanac around the model, which we use in our comparisons.

\paragraph{Programs that use the forecaster inside.} We tested which tailored programs depend on the forecaster inside them. On the recent sources we compared their forecasts with each of the six models inside, and on the older benchmarks we inserted artificial forecasts on a sample of tasks. The output changes for 223 of all 290~programs. On the recent sources these are 52~programs of Claude Opus~5.6 and 18 of gpt-6.3-astra out of 54 each, on GIFT-Eval 50 and 40 out of 55, and on long horizons 16 and 14 out of 18 with 720~values and 18 and 15 out of 18 with the whole past. The other programs forecast on their own and use the starting point only as a fallback. Section~\ref{sec:res-plug} covers only programs whose output changes. The 18~programs of gpt-6.3-astra on the recent sources also improve all six models, by 3.2\% to 9.6\%.

\paragraph{Attempts without a gain.} On the recent sources we also tried programs that read all series of a source at once, weights that follow the errors of past weeks, and a second round in which Claude Opus~5.6 merged the programs of both LLMs. None of them was more accurate than the plain average of two programs. On GIFT-Eval, networks whose weights an LLM wrote by hand were less accurate than programs.

\paragraph{Fine-tuning.} We fine-tune Chronos-2 on the histories up to 31~October with the training routine of its public package. For each source, the replay of earlier weeks chooses among four training settings and the original model. This choice is made separately with and without the almanac. Each time it selects a fine-tuned version for six of the fifty-four sources, five of which are the same, and keeps the original model for the others.

\paragraph{Direct forecasts by the LLM.} Claude Opus~5.6 receives the description of a source and all its histories and returns nine quantiles for each of the next seven days. We tested this on the eighteen sources with daily values among the first thirty. The errors of these forecasts differ from those of the tailored programs by $-$1.1\% in MASE and $+$0.4\% in CRPS, where negative values mean that the direct forecasts are more accurate. Neither difference is significant.

\section{Contamination Checks}
\label{app:know}

We added these checks after the main results, and they change none of the programs.

\paragraph{Recognition.} We gave Claude Opus~5.6 the histories of the eleven standard datasets without names, units, places and years, and multiplied all values by a constant. Since it named every dataset correctly, we then hid more. The LLM saw at most a hundred series per dataset, in random order and each with its own scale. The first days or weeks were missing, and all dates were shifted by whole weeks. Each ETT dataset was also mixed with two series from its sister dataset. We opened three new sessions for each dataset, and the LLM recognised the data in all of them. It also noticed that the ETT series were mixed, and it relied on clues such as the smallest step between two values, the ratio of the extremes and the dips on public holidays.

\begin{figure}[!htbp]
\centering
\includegraphics[width=\textwidth]{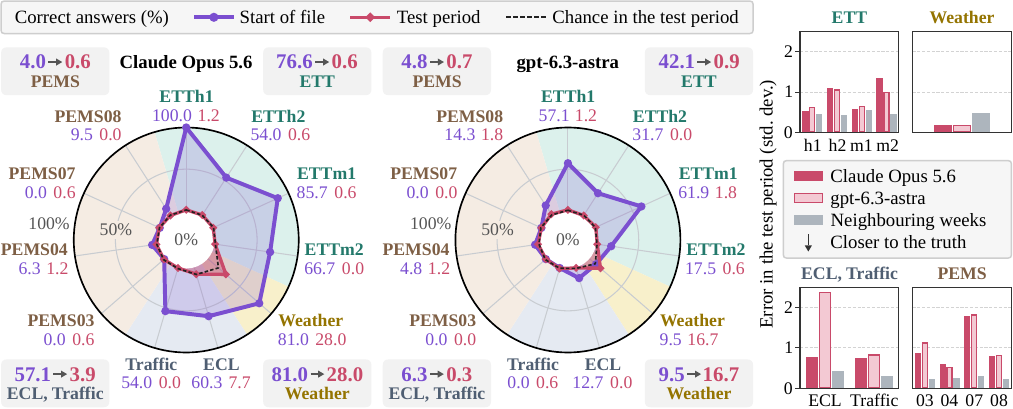}
\caption{Recitation of the standard datasets by both LLMs. They know some values at the start of the files, but in the test period they are right about as often as by chance and less accurate than a guess from neighbouring weeks, except on Weather. Discs show the share of answers within 0.5\% of the true value, with group means in the corners. Chance scores the same answers against the true values one to four weeks earlier or later. Bars show mean absolute errors in standard deviations of the series, and the guess uses the true values of these neighbouring weeks.}
\label{fig:recite}
\end{figure}

\paragraph{Recitation.} Recognising a dataset does not mean remembering its values. We asked both LLMs, without any tools, for the values of each dataset at 57~times. Nine of them lie at the start of the file, 24 at random before the test period and 24 at random in it. Both LLMs know some values at the start of the files (Figure~\ref{fig:recite}). In the test periods, their answers are correct about as often as by chance, and they are further from the truth than the values of a neighbouring week. Weather is the exception, since both LLMs roughly remember the air pressure and the temperature in Jena on the days of 2020. The 24~times before the test period give the same picture. The programs for Weather contain no values for single days, only averages over the year and the usual difference of each month.

\paragraph{New data for Weather.} The weather station publishes its measurements. We could therefore test the Weather programs, without any change, on values from 1~November to 30~December 2026, after the knowledge cutoff of both LLMs. Their squared error is 21.7\% lower than that of Chronos-2 with 720 past values and 11.0\% lower with the longest history. This is close to the differences of 22.1\% and 10.9\% on the original test period in 2020. The new test has 109~starting points, one every twelve hours, for all 21~series.

\paragraph{Results without Weather.} The main results hardly change without Weather. The lead over AsyTO on the standard datasets goes from 9.0\% to 8.8\%, and the lead over Chronos-2 with the longest histories from 18.0\% to 18.7\%.

\paragraph{Effect of the description.} An LLM reads a short description of a recent source before it writes the program. To test the effect of this description, we removed it together with the units, the places and the names of the series. We also multiplied all values of a source by a constant and moved all dates back by 28~years, which keeps the weekdays. Since the almanac is written from the description, the general program that the LLM starts from had no almanac either. Claude Opus~5.6 then wrote one new program for each of the fifty-four sources. Compared with the general program without the almanac, the new programs lower MASE by 8.7\% and CRPS by 10.4\%. The programs that the same LLM wrote with the description and the almanac lower them by 10.7\% and 13.1\%. About four fifths of the gain thus remains. Without the description, the programs are still 10.4\% better than Chronos-2 in MASE and 12.1\% better in CRPS, compared with 12.4\% and 14.8\% for the programs that the same LLM wrote with both. The LLM also seems to learn much from the values alone, since its reports name the measured quantity correctly for all but four sources, although the material does not name it.

\section{Details of the Interpretability Analysis}
\label{app:interp}

We made these analyses after the main results and changed no program because of them.

\paragraph{Dissection.} We chose the program for PEMS03 because it makes its forecast on its own and writes it as a product of parts. We run each version of the program for PEMS03 on all 37{,}948 forecasts of the test, and the full program reproduces its original error. Without the rule for weekends, the program uses the curve of a working day on Saturdays and Sundays. Without the deviation, it multiplies the curve by the level alone. The averages that replace the 27 points are taken at 288 times of day for four kinds of day, over the history that the LLM had read and without holidays. The linear regression is the one of Appendix~\ref{app:tests}. The program was written by Claude Opus~5.6 alone, whereas HeurTS-Tailored averages two programs and has an MSE of 0.131 on this dataset.

\paragraph{Writing loop.} In the 145 sessions of Claude Opus~5.6, the LLM runs the replay tool three times in the median, and the median session takes twelve minutes.

\paragraph{Agreement between the programs.} For each source, we subtract the median forecast of HeurTS-General with the almanac from that of each tailored program and correlate the two differences over all steps. A step counts as changed when the difference exceeds 2\% of the mean absolute error of the starting point. Both programs change 74\% of the steps, and 80\% of these changes have the same direction. Where they agree, the error is 5.1\% lower than that of the starting point for a single program and 5.9\% lower for the average of both. Where they disagree, the error of a single program is 1.2\% higher. For the average of a pretrained model and a program that agree, the error is 5.2\% lower, so this gain is not specific to the two programs. The comparison with pretrained models uses the six models with the almanac.

\paragraph{Classification of the changes.} After each session, the LLM wrote a short report on the changes that it had made. Gemini~4 Neon and gpt-6.3-astra each read all 108 reports and assigned every program to any of eleven kinds of change. The kind that concerns the level counts changes in both directions, although most programs let a deviation fade faster. We count a source only if both assign the same kind to both of its programs. Over ten kinds of change, the two classifications agree with an average kappa of 0.91. They disagree on the eleventh kind, changes of the width of the predicted range, which we therefore leave out. Since gpt-6.3-astra also wrote half of the programs, we do not rely on its classification alone.

\paragraph{Return to the usual level.} For each series and week of the recent sources with at least five weeks of history, we take the mean of the last week, of up to eight weeks before it and of the median forecast for the next seven days, and divide the differences by the standard deviation of the series. A regression through the origin then gives the part of the deviation that a forecast keeps, and the same regression on the true values gives the part that remains in the data. For sources with at least five series, we first subtract the change that they share in a week, since it also contains the season and Christmas. Without this step the parts are larger and closer together, with 75\% in the data, 80\% for the starting point, 81\% for Chronos-2, 75\% for Chronos-3 Large, and 70\% and 72\% for the two programs. One source has too few forecasts for this analysis. The pattern also holds for single days. On the four standard and six additional datasets with hourly values, 66\% of the difference between the mean of the last day and that of the last 720 values remains on the first day, 29\% in steps 25 to 96 and 23\% to 27\% in later periods.

\section{Further Results}
\label{app:results}

\begin{figure}[H]
\centering
\includegraphics[width=\textwidth]{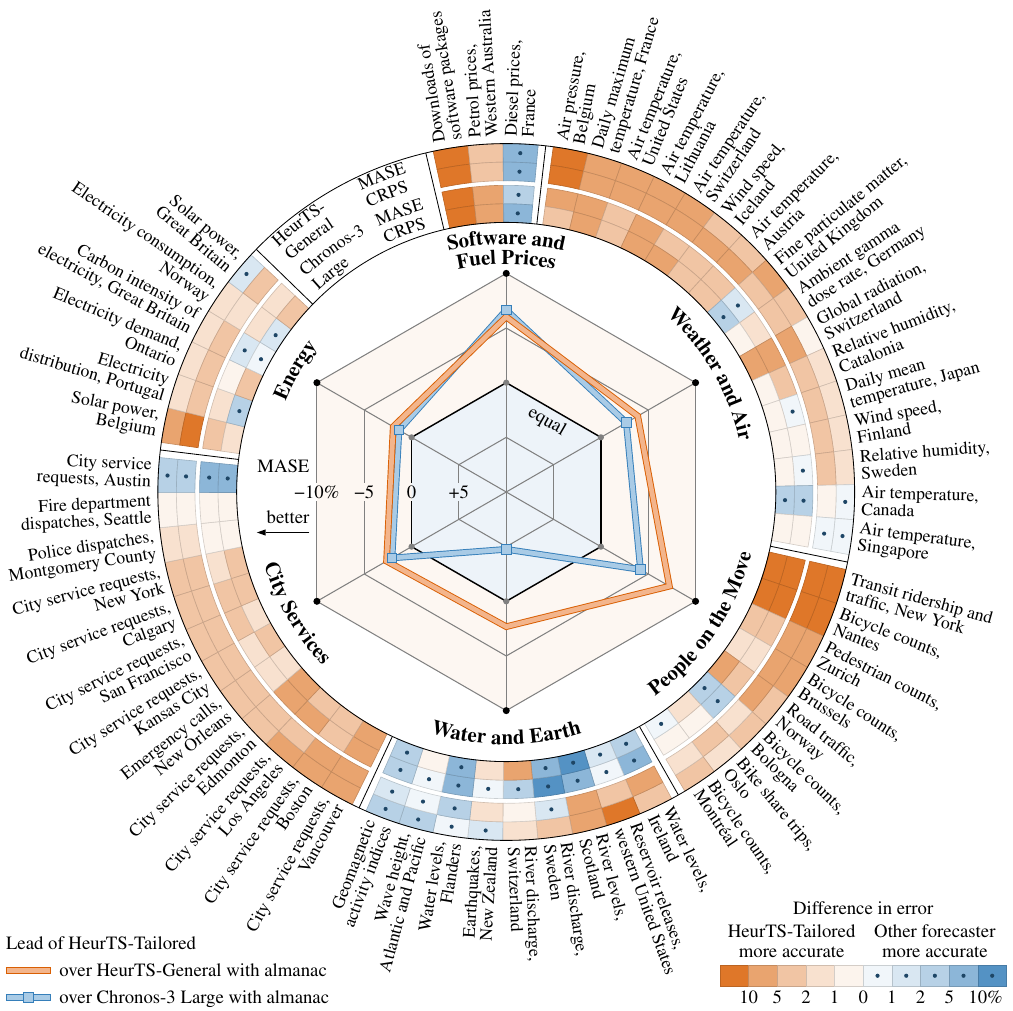}
\caption{Comparison on each of the fifty-four recent sources with HeurTS-General and Chronos-3 Large, which both have the almanac. Every source has four cells, which are orange where HeurTS-Tailored is more accurate and blue with a dot where the other forecaster is. The radar shows the mean difference in MASE for six groups of sources, and a line further out is better for HeurTS-Tailored.}
\label{fig:sourcelist}
\end{figure}

\begin{figure}[H]
\centering
\includegraphics[width=\textwidth]{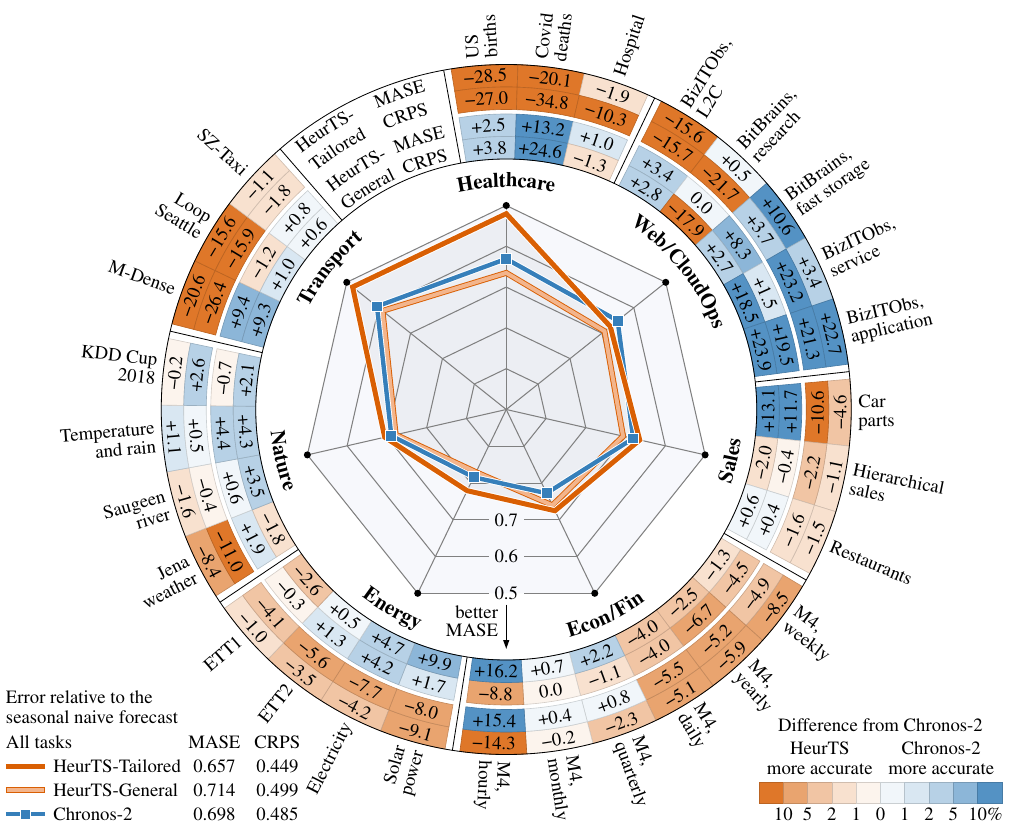}
\caption{Comparison with Chronos-2 on each dataset of GIFT-Eval. The ring gives the difference in percent, orange where HeurTS is more accurate. The radar shows the MASE relative to the seasonal naive forecast, which is at the centre, as the mean over the datasets of a domain. Further out is better.}
\label{fig:giftlist}
\end{figure}

Table~\ref{tab:steps} lists the numbers behind Figure~\ref{fig:steps}. Table~\ref{tab:trainedmae} repeats the comparison with the thirteen trained models for the absolute error. Table~\ref{tab:oldtl} lists the results on each dataset with long horizons, and Table~\ref{tab:newci} the differences on the recent sources. Figure~\ref{fig:sourcelist} shows each recent source, and Figure~\ref{fig:giftlist} each dataset of GIFT-Eval.

\begin{table}[H]
\centering
\footnotesize
\setlength{\tabcolsep}{2pt}\aboverulesep=0pt\belowrulesep=0pt\renewcommand{\arraystretch}{.72}\setlength{\extrarowheight}{6.6pt}
\caption{Differences in error on the fifty-four recent sources, in percent. Negative values favour the programs. The upper part compares the tailored programs, which use the almanac, with other forecasters, and on the right gives the change when the programs of Claude Opus~5.6 correct a forecaster that already has the almanac, on the 52~sources where they use it. The lower part compares the programs by each LLM with two forecasters that have the almanac. Grey values are not significant. Fine-tuning was used for six sources (Appendix~\ref{app:tests}).}
\label{tab:newci}
\begin{tabular}{p{\dimexpr\textwidth-.5in-6\dimexpr.705in\relax-16\tabcolsep\relax}>{\raggedleft\arraybackslash}p{.5in}*{6}{p{.705in}}}
\toprule
\rowcolor{apHead}\textbf{HeurTS-Tailored against} & \textbf{Weights} & \multicolumn{2}{c}{\textbf{History alone}} & \multicolumn{2}{c}{\textbf{With almanac}} & \multicolumn{2}{c}{\textbf{Corrected by programs}} \\
\rowcolor{apHead} &  & MASE & CRPS & MASE & CRPS & MASE & CRPS \\
\midrule
\rowcolor{apC}HeurTS-General & 0 & \makebox[23pt][r]{$-$11.1}\hspace{3pt}\hspace{10.84pt}\textcolor{apO}{\rule[-0.6pt]{12.16pt}{6.2pt}}\textcolor{black!60}{\rule[-1.6pt]{.6pt}{8.6pt}} & \makebox[23pt][r]{$-$13.5}\hspace{3pt}\hspace{8.21pt}\textcolor{apO}{\rule[-0.6pt]{14.79pt}{6.2pt}}\textcolor{black!60}{\rule[-1.6pt]{.6pt}{8.6pt}} & \makebox[23pt][r]{$-$3.8}\hspace{3pt}\hspace{18.84pt}\textcolor{apO}{\rule[-0.6pt]{4.16pt}{6.2pt}}\textcolor{black!60}{\rule[-1.6pt]{.6pt}{8.6pt}} & \makebox[23pt][r]{$-$4.3}\hspace{3pt}\hspace{18.29pt}\textcolor{apO}{\rule[-0.6pt]{4.71pt}{6.2pt}}\textcolor{black!60}{\rule[-1.6pt]{.6pt}{8.6pt}} & \makebox[23pt][r]{$-$3.3}\hspace{3pt}\hspace{19.39pt}\textcolor{apO}{\rule[-0.6pt]{3.61pt}{6.2pt}}\textcolor{black!60}{\rule[-1.6pt]{.6pt}{8.6pt}} & \makebox[23pt][r]{$-$3.9}\hspace{3pt}\hspace{18.73pt}\textcolor{apO}{\rule[-0.6pt]{4.27pt}{6.2pt}}\textcolor{black!60}{\rule[-1.6pt]{.6pt}{8.6pt}} \\
\rowcolor{apB}Chronos-2 & 119M & \makebox[23pt][r]{$-$12.8}\hspace{3pt}\hspace{8.98pt}\textcolor{apO}{\rule[-0.6pt]{14.02pt}{6.2pt}}\textcolor{black!60}{\rule[-1.6pt]{.6pt}{8.6pt}} & \makebox[23pt][r]{$-$15.2}\hspace{3pt}\hspace{6.35pt}\textcolor{apO}{\rule[-0.6pt]{16.65pt}{6.2pt}}\textcolor{black!60}{\rule[-1.6pt]{.6pt}{8.6pt}} & \makebox[23pt][r]{$-$6.0}\hspace{3pt}\hspace{16.43pt}\textcolor{apO}{\rule[-0.6pt]{6.57pt}{6.2pt}}\textcolor{black!60}{\rule[-1.6pt]{.6pt}{8.6pt}} & \makebox[23pt][r]{$-$6.7}\hspace{3pt}\hspace{15.66pt}\textcolor{apO}{\rule[-0.6pt]{7.34pt}{6.2pt}}\textcolor{black!60}{\rule[-1.6pt]{.6pt}{8.6pt}} & \makebox[23pt][r]{$-$5.1}\hspace{3pt}\hspace{17.41pt}\textcolor{apO}{\rule[-0.6pt]{5.59pt}{6.2pt}}\textcolor{black!60}{\rule[-1.6pt]{.6pt}{8.6pt}} & \makebox[23pt][r]{$-$5.5}\hspace{3pt}\hspace{16.98pt}\textcolor{apO}{\rule[-0.6pt]{6.02pt}{6.2pt}}\textcolor{black!60}{\rule[-1.6pt]{.6pt}{8.6pt}} \\
\rowcolor{apB}Chronos-2, optional fine-tuning & 119M & \makebox[23pt][r]{$-$14.6}\hspace{3pt}\hspace{7.01pt}\textcolor{apO}{\rule[-0.6pt]{15.99pt}{6.2pt}}\textcolor{black!60}{\rule[-1.6pt]{.6pt}{8.6pt}} & \makebox[23pt][r]{$-$17.9}\hspace{3pt}\hspace{3.40pt}\textcolor{apO}{\rule[-0.6pt]{19.60pt}{6.2pt}}\textcolor{black!60}{\rule[-1.6pt]{.6pt}{8.6pt}} & \makebox[23pt][r]{$-$7.5}\hspace{3pt}\hspace{14.79pt}\textcolor{apO}{\rule[-0.6pt]{8.21pt}{6.2pt}}\textcolor{black!60}{\rule[-1.6pt]{.6pt}{8.6pt}} & \makebox[23pt][r]{$-$8.9}\hspace{3pt}\hspace{13.25pt}\textcolor{apO}{\rule[-0.6pt]{9.75pt}{6.2pt}}\textcolor{black!60}{\rule[-1.6pt]{.6pt}{8.6pt}} & -- & -- \\
\rowcolor{apA}Chronos-Bolt Base & 205M & \makebox[23pt][r]{$-$15.3}\hspace{3pt}\hspace{6.24pt}\textcolor{apO}{\rule[-0.6pt]{16.76pt}{6.2pt}}\textcolor{black!60}{\rule[-1.6pt]{.6pt}{8.6pt}} & \makebox[23pt][r]{$-$20.3}\hspace{3pt}\hspace{0.77pt}\textcolor{apO}{\rule[-0.6pt]{22.23pt}{6.2pt}}\textcolor{black!60}{\rule[-1.6pt]{.6pt}{8.6pt}} & \makebox[23pt][r]{$-$8.5}\hspace{3pt}\hspace{13.69pt}\textcolor{apO}{\rule[-0.6pt]{9.31pt}{6.2pt}}\textcolor{black!60}{\rule[-1.6pt]{.6pt}{8.6pt}} & \makebox[23pt][r]{$-$12.0}\hspace{3pt}\hspace{9.86pt}\textcolor{apO}{\rule[-0.6pt]{13.14pt}{6.2pt}}\textcolor{black!60}{\rule[-1.6pt]{.6pt}{8.6pt}} & \makebox[23pt][r]{$-$6.9}\hspace{3pt}\hspace{15.44pt}\textcolor{apO}{\rule[-0.6pt]{7.56pt}{6.2pt}}\textcolor{black!60}{\rule[-1.6pt]{.6pt}{8.6pt}} & \makebox[23pt][r]{$-$9.1}\hspace{3pt}\hspace{13.03pt}\textcolor{apO}{\rule[-0.6pt]{9.97pt}{6.2pt}}\textcolor{black!60}{\rule[-1.6pt]{.6pt}{8.6pt}} \\
\rowcolor{apA}TiRex-2 & 82.5M & \makebox[23pt][r]{$-$12.0}\hspace{3pt}\hspace{9.86pt}\textcolor{apO}{\rule[-0.6pt]{13.14pt}{6.2pt}}\textcolor{black!60}{\rule[-1.6pt]{.6pt}{8.6pt}} & \makebox[23pt][r]{$-$14.6}\hspace{3pt}\hspace{7.01pt}\textcolor{apO}{\rule[-0.6pt]{15.99pt}{6.2pt}}\textcolor{black!60}{\rule[-1.6pt]{.6pt}{8.6pt}} & \makebox[23pt][r]{$-$4.1}\hspace{3pt}\hspace{18.51pt}\textcolor{apO}{\rule[-0.6pt]{4.49pt}{6.2pt}}\textcolor{black!60}{\rule[-1.6pt]{.6pt}{8.6pt}} & \makebox[23pt][r]{$-$5.0}\hspace{3pt}\hspace{17.52pt}\textcolor{apO}{\rule[-0.6pt]{5.48pt}{6.2pt}}\textcolor{black!60}{\rule[-1.6pt]{.6pt}{8.6pt}} & \makebox[23pt][r]{$-$3.4}\hspace{3pt}\hspace{19.28pt}\textcolor{apO}{\rule[-0.6pt]{3.72pt}{6.2pt}}\textcolor{black!60}{\rule[-1.6pt]{.6pt}{8.6pt}} & \makebox[23pt][r]{$-$4.1}\hspace{3pt}\hspace{18.51pt}\textcolor{apO}{\rule[-0.6pt]{4.49pt}{6.2pt}}\textcolor{black!60}{\rule[-1.6pt]{.6pt}{8.6pt}} \\
\rowcolor{apA}Toto 2.0 & 1{,}041M & \makebox[23pt][r]{$-$11.4}\hspace{3pt}\hspace{10.51pt}\textcolor{apO}{\rule[-0.6pt]{12.49pt}{6.2pt}}\textcolor{black!60}{\rule[-1.6pt]{.6pt}{8.6pt}} & \makebox[23pt][r]{$-$14.0}\hspace{3pt}\hspace{7.67pt}\textcolor{apO}{\rule[-0.6pt]{15.33pt}{6.2pt}}\textcolor{black!60}{\rule[-1.6pt]{.6pt}{8.6pt}} & \makebox[23pt][r]{$-$4.1}\hspace{3pt}\hspace{18.51pt}\textcolor{apO}{\rule[-0.6pt]{4.49pt}{6.2pt}}\textcolor{black!60}{\rule[-1.6pt]{.6pt}{8.6pt}} & \makebox[23pt][r]{$-$5.2}\hspace{3pt}\hspace{17.30pt}\textcolor{apO}{\rule[-0.6pt]{5.70pt}{6.2pt}}\textcolor{black!60}{\rule[-1.6pt]{.6pt}{8.6pt}} & \makebox[23pt][r]{$-$3.4}\hspace{3pt}\hspace{19.28pt}\textcolor{apO}{\rule[-0.6pt]{3.72pt}{6.2pt}}\textcolor{black!60}{\rule[-1.6pt]{.6pt}{8.6pt}} & \makebox[23pt][r]{$-$4.1}\hspace{3pt}\hspace{18.51pt}\textcolor{apO}{\rule[-0.6pt]{4.49pt}{6.2pt}}\textcolor{black!60}{\rule[-1.6pt]{.6pt}{8.6pt}} \\
\rowcolor{apA}Chronos-3 Tiny & 24.7M & \makebox[23pt][r]{$-$10.1}\hspace{3pt}\hspace{11.94pt}\textcolor{apO}{\rule[-0.6pt]{11.06pt}{6.2pt}}\textcolor{black!60}{\rule[-1.6pt]{.6pt}{8.6pt}} & \makebox[23pt][r]{$-$12.8}\hspace{3pt}\hspace{8.98pt}\textcolor{apO}{\rule[-0.6pt]{14.02pt}{6.2pt}}\textcolor{black!60}{\rule[-1.6pt]{.6pt}{8.6pt}} & \makebox[23pt][r]{$-$3.0}\hspace{3pt}\hspace{19.71pt}\textcolor{apO}{\rule[-0.6pt]{3.29pt}{6.2pt}}\textcolor{black!60}{\rule[-1.6pt]{.6pt}{8.6pt}} & \makebox[23pt][r]{$-$3.7}\hspace{3pt}\hspace{18.95pt}\textcolor{apO}{\rule[-0.6pt]{4.05pt}{6.2pt}}\textcolor{black!60}{\rule[-1.6pt]{.6pt}{8.6pt}} & \makebox[23pt][r]{$-$3.0}\hspace{3pt}\hspace{19.71pt}\textcolor{apO}{\rule[-0.6pt]{3.29pt}{6.2pt}}\textcolor{black!60}{\rule[-1.6pt]{.6pt}{8.6pt}} & \makebox[23pt][r]{$-$3.5}\hspace{3pt}\hspace{19.17pt}\textcolor{apO}{\rule[-0.6pt]{3.83pt}{6.2pt}}\textcolor{black!60}{\rule[-1.6pt]{.6pt}{8.6pt}} \\
\rowcolor{apA}Chronos-3 Large & 1{,}508M & \makebox[23pt][r]{$-$7.7}\hspace{3pt}\hspace{14.57pt}\textcolor{apO}{\rule[-0.6pt]{8.43pt}{6.2pt}}\textcolor{black!60}{\rule[-1.6pt]{.6pt}{8.6pt}} & \makebox[23pt][r]{$-$9.6}\hspace{3pt}\hspace{12.49pt}\textcolor{apO}{\rule[-0.6pt]{10.51pt}{6.2pt}}\textcolor{black!60}{\rule[-1.6pt]{.6pt}{8.6pt}} & \makebox[23pt][r]{$-$1.6}\hspace{3pt}\hspace{21.25pt}\textcolor{apO}{\rule[-0.6pt]{1.75pt}{6.2pt}}\textcolor{black!60}{\rule[-1.6pt]{.6pt}{8.6pt}} & \makebox[23pt][r]{$-$2.1}\hspace{3pt}\hspace{20.70pt}\textcolor{apO}{\rule[-0.6pt]{2.30pt}{6.2pt}}\textcolor{black!60}{\rule[-1.6pt]{.6pt}{8.6pt}} & \makebox[23pt][r]{$-$2.1}\hspace{3pt}\hspace{20.70pt}\textcolor{apO}{\rule[-0.6pt]{2.30pt}{6.2pt}}\textcolor{black!60}{\rule[-1.6pt]{.6pt}{8.6pt}} & \makebox[23pt][r]{$-$2.6}\hspace{3pt}\hspace{20.15pt}\textcolor{apO}{\rule[-0.6pt]{2.85pt}{6.2pt}}\textcolor{black!60}{\rule[-1.6pt]{.6pt}{8.6pt}} \\
\midrule
\rowcolor{apHead}\textbf{Programs written by} &  & \multicolumn{2}{c}{\textbf{HeurTS-General}} & \multicolumn{2}{c}{\textbf{Chronos-3 Large}} & \multicolumn{2}{c}{} \\
\midrule
\rowcolor{apA}gpt-6.3-astra &  & \makebox[23pt][r]{$-$2.7}\hspace{3pt}\hspace{20.04pt}\textcolor{apO}{\rule[-0.6pt]{2.96pt}{6.2pt}}\textcolor{black!60}{\rule[-1.6pt]{.6pt}{8.6pt}} & \makebox[23pt][r]{$-$2.9}\hspace{3pt}\hspace{19.82pt}\textcolor{apO}{\rule[-0.6pt]{3.18pt}{6.2pt}}\textcolor{black!60}{\rule[-1.6pt]{.6pt}{8.6pt}} & \makebox[23pt][r]{\textcolor{gray}{$-$0.6}}\hspace{3pt}\hspace{22.34pt}\textcolor{apG}{\rule[-0.6pt]{0.66pt}{6.2pt}}\textcolor{black!60}{\rule[-1.6pt]{.6pt}{8.6pt}} & \makebox[23pt][r]{\textcolor{gray}{$-$0.7}}\hspace{3pt}\hspace{22.23pt}\textcolor{apG}{\rule[-0.6pt]{0.77pt}{6.2pt}}\textcolor{black!60}{\rule[-1.6pt]{.6pt}{8.6pt}} &  &  \\
\rowcolor{apA}Claude Opus 5.6 &  & \makebox[23pt][r]{$-$3.3}\hspace{3pt}\hspace{19.39pt}\textcolor{apO}{\rule[-0.6pt]{3.61pt}{6.2pt}}\textcolor{black!60}{\rule[-1.6pt]{.6pt}{8.6pt}} & \makebox[23pt][r]{$-$3.9}\hspace{3pt}\hspace{18.73pt}\textcolor{apO}{\rule[-0.6pt]{4.27pt}{6.2pt}}\textcolor{black!60}{\rule[-1.6pt]{.6pt}{8.6pt}} & \makebox[23pt][r]{\textcolor{gray}{$-$1.2}}\hspace{3pt}\hspace{21.69pt}\textcolor{apG}{\rule[-0.6pt]{1.31pt}{6.2pt}}\textcolor{black!60}{\rule[-1.6pt]{.6pt}{8.6pt}} & \makebox[23pt][r]{\textcolor{gray}{$-$1.6}}\hspace{3pt}\hspace{21.25pt}\textcolor{apG}{\rule[-0.6pt]{1.75pt}{6.2pt}}\textcolor{black!60}{\rule[-1.6pt]{.6pt}{8.6pt}} &  &  \\
\rowcolor{apC}\textbf{Average of the two} &  & \makebox[23pt][r]{$-$3.8}\hspace{3pt}\hspace{18.84pt}\textcolor{apO}{\rule[-0.6pt]{4.16pt}{6.2pt}}\textcolor{black!60}{\rule[-1.6pt]{.6pt}{8.6pt}} & \makebox[23pt][r]{$-$4.3}\hspace{3pt}\hspace{18.29pt}\textcolor{apO}{\rule[-0.6pt]{4.71pt}{6.2pt}}\textcolor{black!60}{\rule[-1.6pt]{.6pt}{8.6pt}} & \makebox[23pt][r]{$-$1.6}\hspace{3pt}\hspace{21.25pt}\textcolor{apO}{\rule[-0.6pt]{1.75pt}{6.2pt}}\textcolor{black!60}{\rule[-1.6pt]{.6pt}{8.6pt}} & \makebox[23pt][r]{$-$2.1}\hspace{3pt}\hspace{20.70pt}\textcolor{apO}{\rule[-0.6pt]{2.30pt}{6.2pt}}\textcolor{black!60}{\rule[-1.6pt]{.6pt}{8.6pt}} &  &  \\
\bottomrule
\end{tabular}
\end{table}

\begin{table}[H]
\centering
\footnotesize
\setlength{\tabcolsep}{1.6pt}\aboverulesep=0pt\belowrulesep=0pt\renewcommand{\arraystretch}{.72}\setlength{\extrarowheight}{7.6pt}
\caption{Mean absolute error on seven standard datasets, with the same setting as Table~\ref{tab:trained}. For Chronos-2 we again take the best of four point forecasts. The last column is the geometric mean. Lower is better. The best value in a column is orange, and the second best is blue. The bars start at zero, and the last row compares HeurTS-Tailored with the best trained model of each column.}
\label{tab:trainedmae}
\begin{tabular}{>{\centering\arraybackslash}p{.14in}p{\dimexpr\textwidth-.14in-7\dimexpr.474in\relax-1.12in-20\tabcolsep\relax}*{7}{>{\centering\arraybackslash}p{.474in}}p{1.12in}}
\toprule
\rowcolor{apHead}\multicolumn{2}{l}{\textbf{Method}} & \makebox[0pt][c]{\textbf{ETTh1}$\downarrow$} & \makebox[0pt][c]{\textbf{ETTh2}$\downarrow$} & \makebox[0pt][c]{\textbf{ETTm1}$\downarrow$} & \makebox[0pt][c]{\textbf{ETTm2}$\downarrow$} & \makebox[0pt][c]{\textbf{Weather}$\downarrow$} & \makebox[0pt][c]{\textbf{ECL}$\downarrow$} & \makebox[0pt][c]{\textbf{Traffic}$\downarrow$} & \textbf{Average}$\downarrow$ \\
\midrule
\rowcolor{apA} & FreTS \citep{yi2023frets} & 0.507 & 0.541 & 0.422 & 0.337 & 0.284 & 0.259 & 0.287 & 0.362\hspace{5pt}\textcolor{white}{\rule[-0.6pt]{52.00pt}{6.2pt}}\hspace{-52.00pt}\textcolor{apG}{\rule[-0.6pt]{51.57pt}{6.2pt}}\hspace{0.43pt} \\
\rowcolor{apA} & DLinear \citep{zeng2023dlinear} & 0.466 & 0.487 & 0.390 & 0.356 & 0.292 & 0.257 & 0.339 & 0.361\hspace{5pt}\textcolor{white}{\rule[-0.6pt]{52.00pt}{6.2pt}}\hspace{-52.00pt}\textcolor{apG}{\rule[-0.6pt]{51.43pt}{6.2pt}}\hspace{0.57pt} \\
\rowcolor{apA} & iTransformer \citep{liu2024itransformer} & 0.491 & 0.425 & 0.404 & 0.338 & 0.293 & 0.256 & 0.264 & 0.344\hspace{5pt}\textcolor{white}{\rule[-0.6pt]{52.00pt}{6.2pt}}\hspace{-52.00pt}\textcolor{apG}{\rule[-0.6pt]{49.01pt}{6.2pt}}\hspace{2.99pt} \\
\rowcolor{apA} & FilterNet \citep{yi2024filternet} & 0.464 & 0.418 & 0.396 & 0.331 & 0.275 & 0.275 & 0.275 & 0.340\hspace{5pt}\textcolor{white}{\rule[-0.6pt]{52.00pt}{6.2pt}}\hspace{-52.00pt}\textcolor{apG}{\rule[-0.6pt]{48.44pt}{6.2pt}}\hspace{3.56pt} \\
\rowcolor{apA} & TQNet \citep{lin2025tqnet} & 0.453 & 0.405 & 0.389 & 0.325 & 0.277 & 0.261 & 0.290 & 0.336\hspace{5pt}\textcolor{white}{\rule[-0.6pt]{52.00pt}{6.2pt}}\hspace{-52.00pt}\textcolor{apG}{\rule[-0.6pt]{47.87pt}{6.2pt}}\hspace{4.13pt} \\
\rowcolor{apA} & MixLinear \citep{ma2026mixlinear} & 0.427 & 0.386 & 0.399 & 0.315 & 0.287 & 0.270 & 0.293 & 0.335\hspace{5pt}\textcolor{white}{\rule[-0.6pt]{52.00pt}{6.2pt}}\hspace{-52.00pt}\textcolor{apG}{\rule[-0.6pt]{47.73pt}{6.2pt}}\hspace{4.27pt} \\
\rowcolor{apA} & FreqCycle \citep{zhang2026freqcycle} & 0.441 & 0.408 & 0.382 & 0.319 & 0.268 & 0.255 & 0.283 & 0.330\hspace{5pt}\textcolor{white}{\rule[-0.6pt]{52.00pt}{6.2pt}}\hspace{-52.00pt}\textcolor{apG}{\rule[-0.6pt]{47.01pt}{6.2pt}}\hspace{4.99pt} \\
\rowcolor{apA} & CycleNet \citep{lin2024cyclenet} & 0.440 & 0.394 & 0.384 & 0.312 & 0.278 & 0.250 & 0.279 & 0.327\hspace{5pt}\textcolor{white}{\rule[-0.6pt]{52.00pt}{6.2pt}}\hspace{-52.00pt}\textcolor{apG}{\rule[-0.6pt]{46.59pt}{6.2pt}}\hspace{5.41pt} \\
\rowcolor{apA} & SparseTSF \citep{lin2024sparsetsf} & 0.423 & 0.385 & 0.383 & 0.313 & 0.280 & 0.258 & 0.277 & 0.326\hspace{5pt}\textcolor{white}{\rule[-0.6pt]{52.00pt}{6.2pt}}\hspace{-52.00pt}\textcolor{apG}{\rule[-0.6pt]{46.44pt}{6.2pt}}\hspace{5.56pt} \\
\rowcolor{apA} & PatchTST \citep{nie2023patchtst} & 0.446 & 0.393 & 0.387 & 0.315 & 0.265 & 0.253 & 0.268 & 0.325\hspace{5pt}\textcolor{white}{\rule[-0.6pt]{52.00pt}{6.2pt}}\hspace{-52.00pt}\textcolor{apG}{\rule[-0.6pt]{46.30pt}{6.2pt}}\hspace{5.70pt} \\
\rowcolor{apA} & FITS \citep{xu2024fits} & 0.430 & 0.383 & 0.379 & 0.312 & 0.261 & 0.257 & 0.280 & 0.323\hspace{5pt}\textcolor{white}{\rule[-0.6pt]{52.00pt}{6.2pt}}\hspace{-52.00pt}\textcolor{apG}{\rule[-0.6pt]{46.02pt}{6.2pt}}\hspace{5.98pt} \\
\rowcolor{apA} & AsyTO \citep{asyto} & 0.428 & 0.392 & 0.375 & 0.313 & 0.262 & 0.251 & 0.280 & 0.322\hspace{5pt}\textcolor{white}{\rule[-0.6pt]{52.00pt}{6.2pt}}\hspace{-52.00pt}\textcolor{apG}{\rule[-0.6pt]{45.87pt}{6.2pt}}\hspace{6.13pt} \\
\rowcolor{apA}\multirow{-13}{*}{\rotatebox[origin=c]{90}{Trained on each dataset}} & PhaseFormer \citep{niu2026phaseformer} & 0.422 & 0.396 & 0.376 & 0.318 & 0.261 & 0.250 & 0.249 & 0.317\hspace{5pt}\textcolor{white}{\rule[-0.6pt]{52.00pt}{6.2pt}}\hspace{-52.00pt}\textcolor{apG}{\rule[-0.6pt]{45.16pt}{6.2pt}}\hspace{6.84pt} \\
\midrule
\rowcolor{apB}\multicolumn{2}{l}{Chronos-2 \citep{ansari2025chronos2}} & 0.406 & 0.381 & 0.379 & \textcolor{apSec}{0.309} & 0.261 & \textcolor{apSec}{0.241} & \textcolor{apSec}{0.236} & \textcolor{apSec}{0.309}\hspace{5pt}\textcolor{white}{\rule[-0.6pt]{52.00pt}{6.2pt}}\hspace{-52.00pt}\textcolor{apSec}{\rule[-0.6pt]{44.01pt}{6.2pt}}\hspace{7.99pt} \\
\midrule
\rowcolor{apC} & \textbf{HeurTS-General}, one for all & \textcolor{apSec}{0.404} & \textcolor{apSec}{0.379} & \textcolor{apSec}{0.370} & 0.311 & \textcolor{apSec}{0.260} & 0.246 & 0.251 & 0.311\hspace{5pt}\textcolor{white}{\rule[-0.6pt]{52.00pt}{6.2pt}}\hspace{-52.00pt}\textcolor{apO}{\rule[-0.6pt]{44.33pt}{6.2pt}}\hspace{7.67pt} \\
\rowcolor{apC} & \textbf{HeurTS-Tailored}, two per dataset & \textbf{\textcolor{apBest}{0.391}} & \textbf{\textcolor{apBest}{0.358}} & \textbf{\textcolor{apBest}{0.353}} & \textbf{\textcolor{apBest}{0.300}} & \textbf{\textcolor{apBest}{0.233}} & \textbf{\textcolor{apBest}{0.237}} & \textbf{\textcolor{apBest}{0.214}} & \textbf{\textcolor{apBest}{0.290}}\hspace{5pt}\textcolor{white}{\rule[-0.6pt]{52.00pt}{6.2pt}}\hspace{-52.00pt}\textcolor{apO}{\rule[-0.6pt]{41.32pt}{6.2pt}}\hspace{10.68pt} \\
\rowcolor{apC}\multirow{-3}{*}{\rotatebox[origin=c]{90}{LLM}} & \textit{vs.\ best trained model} & \makebox[0pt][c]{\textit{($-$7.3\%)}} & \makebox[0pt][c]{\textit{($-$6.6\%)}} & \makebox[0pt][c]{\textit{($-$5.8\%)}} & \makebox[0pt][c]{\textit{($-$4.0\%)}} & \makebox[0pt][c]{\textit{($-$10.7\%)}} & \makebox[0pt][c]{\textit{($-$5.4\%)}} & \makebox[0pt][c]{\textit{($-$14.2\%)}} & \textit{($-$8.5\%)} \\
\bottomrule
\end{tabular}
\end{table}

\begin{table}[H]
\centering
\footnotesize
\setlength{\tabcolsep}{2.4pt}\aboverulesep=0pt\belowrulesep=0pt\renewcommand{\arraystretch}{.72}\setlength{\extrarowheight}{5pt}
\caption{Ablation of the information given to the LLM. The numbers are differences in error from Chronos-2 in percent, and lower is better. Long horizons are the eleven standard and the seven other datasets with 720 past values. Each of the first two rows is the averaged forecast of eight programs by gpt-6.3-astra. The third row is HeurTS-General, which combines programs by both LLMs, and the last one is HeurTS-Tailored. A mark in brackets means that the LLM receives this information only through HeurTS-General, its starting point. The tailored programs also use the almanac.}
\label{tab:steps}
\begin{tabular}{p{1.42in}*{4}{>{\centering\arraybackslash}p{.62in}}*{4}{>{\centering\arraybackslash}p{.56in}}}
\toprule
 & \multicolumn{4}{c}{\textbf{Information Given to the LLM}} & \multicolumn{2}{c}{\textbf{Long Horizons}} & \multicolumn{2}{c}{\textbf{GIFT-Eval}} \\
\cmidrule(lr){2-5}\cmidrule(lr){6-7}\cmidrule(l){8-9}
 & Task & Obser- & Practice & Past of & Eleven & Seven &  &  \\
\textbf{Programs by} & text & vations & scores & the dataset & MSE & MSE & MASE & CRPS \\
\midrule
Eight by gpt-6.3-astra & \textcolor{apYes}{\ding{51}} & \textcolor{apNo}{\ding{55}} & \textcolor{apNo}{\ding{55}} & \textcolor{apNo}{\ding{55}} & $+$4.3 & $+$13.1 & $+$4.0 & $+$5.0 \\
Eight by gpt-6.3-astra & \textcolor{apYes}{\ding{51}} & \textcolor{apYes}{\ding{51}} & \textcolor{apNo}{\ding{55}} & \textcolor{apNo}{\ding{55}} & $-$0.7 & $+$5.2 & $+$3.7 & $+$5.1 \\
HeurTS-General & \textcolor{apYes}{\ding{51}} & \textcolor{apYes}{\ding{51}} & \textcolor{apYes}{\ding{51}} & \textcolor{apNo}{\ding{55}} & $-$6.4 & $+$1.4 & $+$2.3 & $+$2.8 \\
\midrule
\rowcolor{apC}\textbf{HeurTS-Tailored} & \textcolor{apYes}{\ding{51}} & \textcolor{apYes}{(\ding{51})} & \textcolor{apYes}{(\ding{51})} & \textcolor{apYes}{\ding{51}} & \textbf{$-$33.3} & \textbf{$-$10.1} & \textbf{$-$5.9} & \textbf{$-$7.6} \\
\bottomrule
\end{tabular}
\end{table}

\begin{table}[H]
\centering
\footnotesize
\setlength{\tabcolsep}{2pt}\aboverulesep=0pt\belowrulesep=0pt\renewcommand{\arraystretch}{.72}\setlength{\extrarowheight}{6.6pt}
\caption{Mean squared error on each dataset with long horizons, averaged over 96, 192, 336 and 720 steps. General and Tailored stand for HeurTS-General and HeurTS-Tailored, and General has no almanac here. Linear is the linear model of Appendix~\ref{app:tests}, which we trained on the standard datasets only. The differences are averages against Chronos-2 with the short or the long history. Lower is better. The best values with a short and with a long history are orange, and the second best are blue.}
\label{tab:oldtl}
\begin{tabular}{>{\centering\arraybackslash}p{.16in}p{\dimexpr\textwidth-.16in-7\dimexpr.56in\relax-18\tabcolsep\relax}*{2}{>{\centering\arraybackslash}p{.56in}}>{\columncolor{apC}\centering\arraybackslash}p{.56in}>{\centering\arraybackslash}p{.56in}*{2}{>{\centering\arraybackslash}p{.56in}}>{\columncolor{apC}\centering\arraybackslash}p{.56in}}
\toprule
\rowcolor{apHead} &  & \multicolumn{4}{c}{\textbf{Last 720 values}} & \multicolumn{2}{c}{\textbf{Last 8{,}192 values}} & \multicolumn{1}{c}{\textbf{All past}} \\
\rowcolor{apHead}\multicolumn{2}{l}{\textbf{Dataset}} & \makebox[0pt][c]{Chronos-2} & \makebox[0pt][c]{General} & \makebox[0pt][c]{Tailored} & \makebox[0pt][c]{Linear} & \makebox[0pt][c]{Chronos-2} & \makebox[0pt][c]{General} & \makebox[0pt][c]{Tailored} \\
\midrule
\multirow{12}{*}{\rotatebox[origin=c]{90}{Standard datasets}} & ETTh1 & 0.407 & \textcolor{apSec}{0.388} & \textbf{\textcolor{apBest}{0.366}} & 0.418 & 0.407 & \textcolor{apSec}{0.388} & \textbf{\textcolor{apBest}{0.371}} \\
 & ETTh2 & 0.364 & 0.340 & \textbf{\textcolor{apBest}{0.323}} & \textcolor{apSec}{0.334} & \textcolor{apSec}{0.328} & 0.336 & \textbf{\textcolor{apBest}{0.319}} \\
 & ETTm1 & 0.401 & 0.364 & \textbf{\textcolor{apBest}{0.323}} & \textcolor{apSec}{0.360} & 0.340 & \textcolor{apSec}{0.320} & \textbf{\textcolor{apBest}{0.289}} \\
 & ETTm2 & 0.272 & \textcolor{apSec}{0.262} & \textbf{\textcolor{apBest}{0.249}} & \textbf{\textcolor{apBest}{0.249}} & 0.242 & \textcolor{apSec}{0.233} & \textbf{\textcolor{apBest}{0.232}} \\
 & Weather & 0.255 & \textcolor{apSec}{0.234} & \textbf{\textcolor{apBest}{0.199}} & 0.240 & 0.218 & \textcolor{apSec}{0.206} & \textbf{\textcolor{apBest}{0.195}} \\
 & ECL & \textcolor{apSec}{0.156} & 0.158 & \textbf{\textcolor{apBest}{0.142}} & 0.157 & \textcolor{apSec}{0.150} & 0.155 & \textbf{\textcolor{apBest}{0.129}} \\
 & Traffic & \textcolor{apSec}{0.383} & 0.404 & \textbf{\textcolor{apBest}{0.322}} & 0.410 & \textcolor{apSec}{0.383} & 0.393 & \textbf{\textcolor{apBest}{0.312}} \\
 & PEMS03 & 0.320 & 0.256 & \textbf{\textcolor{apBest}{0.131}} & \textcolor{apSec}{0.158} & 0.157 & \textcolor{apSec}{0.127} & \textbf{\textcolor{apBest}{0.087}} \\
 & PEMS04 & 0.337 & 0.298 & \textcolor{apSec}{0.137} & \textbf{\textcolor{apBest}{0.112}} & 0.137 & \textcolor{apSec}{0.108} & \textbf{\textcolor{apBest}{0.085}} \\
 & PEMS07 & 0.279 & 0.253 & \textcolor{apSec}{0.114} & \textbf{\textcolor{apBest}{0.092}} & 0.092 & \textcolor{apSec}{0.079} & \textbf{\textcolor{apBest}{0.070}} \\
 & PEMS08 & 0.472 & 0.465 & \textcolor{apSec}{0.234} & \textbf{\textcolor{apBest}{0.229}} & 0.153 & \textbf{\textcolor{apBest}{0.129}} & \textcolor{apSec}{0.147} \\
\cmidrule[.03em]{2-9}
 & \textit{vs.\ Chronos-2 (\%)} & \textit{0.0} & \textit{$-$6.4} & \textit{$-$33.3} & \textit{$-$29.8} & \textit{0.0} & \textit{$-$7.8} & \textit{$-$18.0} \\
\midrule
\multirow{8}{*}{\rotatebox[origin=c]{90}{Additional datasets}} & Buildings, site Bear & \textcolor{apSec}{0.307} & 0.318 & \textbf{\textcolor{apBest}{0.247}} & -- & \textcolor{apSec}{0.280} & 0.291 & \textbf{\textcolor{apBest}{0.223}} \\
 & Buildings, site Hog & \textcolor{apSec}{0.399} & 0.409 & \textbf{\textcolor{apBest}{0.379}} & -- & \textcolor{apSec}{0.371} & 0.401 & \textbf{\textcolor{apBest}{0.348}} \\
 & Households in London & \textcolor{apSec}{0.622} & 0.626 & \textbf{\textcolor{apBest}{0.609}} & -- & \textcolor{apSec}{0.603} & 0.620 & \textbf{\textcolor{apBest}{0.596}} \\
 & Cloud servers & \textbf{\textcolor{apBest}{2.241}} & 2.346 & \textcolor{apSec}{2.246} & -- & \textbf{\textcolor{apBest}{2.208}} & 2.601 & \textcolor{apSec}{2.268} \\
 & Households, Borealis & 1.093 & \textcolor{apSec}{1.015} & \textbf{\textcolor{apBest}{1.000}} & -- & 1.064 & \textcolor{apSec}{1.000} & \textbf{\textcolor{apBest}{0.981}} \\
 & Grid load, New England & \textcolor{apSec}{0.264} & 0.279 & \textbf{\textcolor{apBest}{0.205}} & -- & \textcolor{apSec}{0.251} & 0.268 & \textbf{\textcolor{apBest}{0.193}} \\
 & Household, Sceaux & 0.607 & \textcolor{apSec}{0.606} & \textbf{\textcolor{apBest}{0.541}} & -- & 0.631 & \textcolor{apSec}{0.591} & \textbf{\textcolor{apBest}{0.536}} \\
\cmidrule[.03em]{2-9}
 & \textit{vs.\ Chronos-2 (\%)} & \textit{0.0} & \textit{$+$1.4} & \textit{$-$10.1} & \textit{--} & \textit{0.0} & \textit{$+$3.5} & \textit{$-$10.6} \\
\bottomrule
\end{tabular}
\end{table}

\FloatBarrier
\section{Complete Programs}
\label{app:examples}

\begin{figure}[!ht]
\centering
\includegraphics[width=\textwidth]{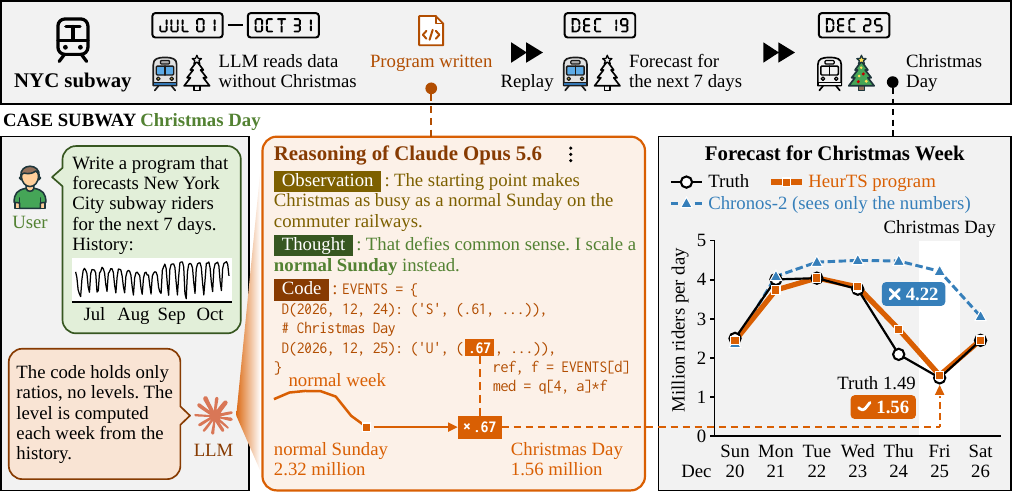}
\caption{A tailored program for the New York City subway. The source also contains other series, such as the commuter railways. The first factor in each row of the code belongs to the subway. The letter U stands for a normal Sunday and S for a normal day of the same weekday. The starting point is the general program with the almanac, which has a factor of .68 for this day. The program was written at the end of December from data up to 31~October. In the replay, it forecasts Christmas from the history up to 19~December. The reasoning is translated from the report of the LLM and shortened, and it is about the commuter railways. For the subway itself, the starting point is too low, with 1.02~million riders on this day.}
\label{fig:subwayfull}
\end{figure}

\begin{figure}[!ht]
\centering
\includegraphics[width=\textwidth]{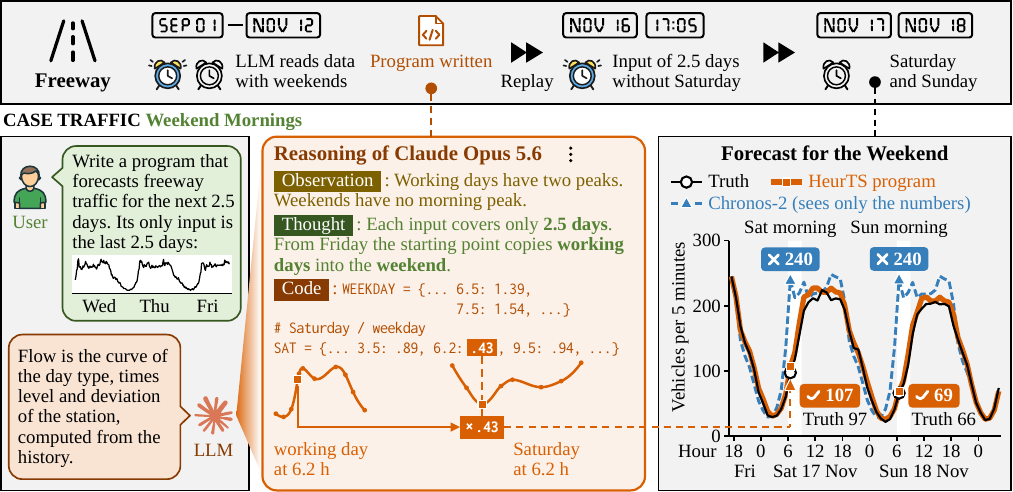}
\caption{A tailored program for one freeway station in PEMS03 in November 2018. The curve in the speech bubble is the input of the program for this forecast, and the LLM had not seen it when it wrote the program. The forecast is drawn as hourly means, and the labels give the mean between 6 and 7 in the morning. For Sundays, the program has a further handwritten curve. The gain in this example is larger than the average on PEMS03. As in Figure~\ref{fig:subwayfull}, the reasoning is translated and shortened.}
\label{fig:traffic}
\end{figure}

This section shows the complete tailored programs behind Figures~\ref{fig:subwayfull} and~\ref{fig:traffic}. Claude Opus~5.6 wrote both. The code is unchanged, and the comments of the first program are translated from Chinese. In both programs, \texttt{base} provides the starting point that the LLM received, which is the general program with the almanac.

\paragraph{Subway.} The task is the one in Appendix~\ref{app:brief}. The description of the source reads as follows.

\begin{quote}
\small
Daily estimates of ridership and vehicle traffic by mode and entry area in the New York metropolitan region. Unit: riders or vehicles. One value is a day. Days follow the local calendar, local time zone America/New\_York.

Series: AAR (Access-A-Ride), BT (Bridges and Tunnels), Bus (Buses), CBD Entries (Central Business District entries), CRZ Entries (Congestion Relief Zone entries), LIRR (Long Island Rail Road), MNR (Metro-North Railroad), SIR (Staten Island Railway), Subway.
\end{quote}

\noindent The history ends on 31~October 2026, so the program contains no value from November or December. Its table of special days holds only ratios. The program computes the level of a normal Sunday every week from the latest history.

\begin{lstlisting}
"""Daily riders and vehicles of the MTA. First replace holidays and single unusual days (storms and the like) in the history by normal days, then forecast a normal week, and finally multiply each day by its holiday factor."""
import datetime as dt
import numpy as np
import base

NAMES = ('Subway', 'Bus', 'LIRR', 'MNR', 'SIR', 'AAR', 'BT', 'CBD Entries')
D = dt.date
# Every special day: (reference day, eight factors). S = normal day of the same weekday, U = normal Sunday, A = normal Saturday. BT and CBD always refer to the same weekday. All of this is common sense about ratios and contains no levels.
EVENTS = {
    D(2026, 11, 1):  ('S', (1.16, .95, 1.13, 1.12, 1.10, .97, .91, .90)),  # marathon, bridges and roads closed, and this day has 25 hours
    D(2026, 11, 3):  ('S', (.93, .88, .96, .96, .86, .94, 1.00, .965)),  # election day, no school
    D(2026, 11, 11): ('S', (.865, .83, .92, .93, .78, .83, .97, .945)),  # Veterans Day
    D(2026, 11, 25): ('S', (.86, .88, .90, .90, .80, .88, 1.015, .945)),
    D(2026, 11, 26): ('U', (.83, .78, 1.00, .93, .75, .69, .86, .74)),  # Thanksgiving
    D(2026, 11, 27): ('A', (.95, .99, 1.10, 1.07, 1.00, .99, .91, .90)),
    D(2026, 11, 28): ('S', (.92, .90, 1.00, 1.00, .86, .93, .97, .965)),
    D(2026, 11, 29): ('S', (.94, .93, 1.04, 1.02, .93, .96, 1.03, .985)),
    D(2026, 12, 21): ('S', (.935, .94, .93, .93, .90, .96, 1.00, 1.00)),
    D(2026, 12, 22): ('S', (.92, .92, .90, .90, .88, .94, 1.00, .99)),
    D(2026, 12, 23): ('S', (.85, .86, .84, .84, .78, .88, 1.005, .95)),
    D(2026, 12, 24): ('S', (.61, .60, .66, .64, .47, .67, .88, .84)),
    D(2026, 12, 25): ('U', (.67, .64, .62, .60, .60, .61, .73, .70)),  # Christmas Day
    D(2026, 12, 26): ('S', (.82, .76, .86, .84, .72, .80, .90, .87)),
}
SHOP = {}  # December weekends of shopping and sightseeing: divided out of the history and multiplied back into the forecast
for _d in (5, 12, 19):
    SHOP[D(2026, 12, _d)] = (1.06, 1., 1.12, 1.10, 1.02, 1., 1., 1.)
    SHOP[D(2026, 12, _d+1)] = (1.05, 1., 1.10, 1.08, 1.02, 1., 1., 1.)
LAST = D(2026, 10, 12)  # holidays up to this day are left to the almanac (the start of school in September is a step, so the weeks around it cannot fill a gap)
HALLOWEEN = D(2026, 10, 31)
Z = np.array([-1.2816, -.8416, -.5244, -.2533, 0, .2533, .5244, .8416, 1.2816])


def clean(y, start, name, i, lim=.15, k0=3):
    """Holidays after the end of October and single unusual days (storms) -> median of the nearest normal days of the same weekday. A whole week that moves together (start of school, new season) is not unusual. Only falls count, since a jump up is mostly the start of school."""
    n = len(y); days = [start.date()+dt.timedelta(j-n) for j in range(n)]; L = np.log(np.maximum(y, 1.)); L[~np.isfinite(y)] = np.nan
    for j, d in enumerate(days):
        if d in SHOP: L[j] -= np.log(SHOP[d][i])
    card = {d for d in (base.CARD.get(name) or {}).get('days', {}) if d <= LAST}
    keep = np.array([d in card for d in days]); bad = np.array([d == HALLOWEEN or d in EVENTS or d in card for d in days]) | ~np.isfinite(L)

    def near(j, k=k0):
        c = sorted((abs(b-j), b) for b in range(j % 7, n, 7) if b != j and not bad[b])[:k]
        return np.median([L[b] for _, b in c]) if len(c) >= 2 else np.nan
    for _ in range(2):
        r = np.array([L[j]-near(j) for j in range(n)]); r2 = np.where(bad, np.nan, r); e = np.full(n, np.nan)
        for j in range(n):
            w = np.r_[r2[max(0, j-4):j], r2[j+1:j+5]]; w = w[np.isfinite(w)]
            if len(w) >= 3: e[j] = r[j]-np.median(w)  # subtract the rise or fall of the whole week
        wk = np.array([d.weekday() >= 5 for d in days]); hit = np.zeros(n, bool)
        for g in (wk, ~wk):
            v = np.abs(e[g & ~bad]); v = v[np.isfinite(v)]
            if len(v) > 5: hit |= g & (e < -max(lim, 5*np.median(v)))
        bad = bad | hit
    bad = bad & ~keep; out = L.copy()
    for j in np.flatnonzero(bad):
        m = near(j)
        if np.isfinite(m): out[j] = m
    return np.where(np.isfinite(out), np.exp(out), y), bad


def plain(x, H, m, freq, start, name):
    """A normal week: the general program with the seasonal curve. The almanac covers only holidays up to 12 October"""
    card = base.CARD.get(name)
    if card is None: return base.refined(x, H, m, freq)
    return np.sort(np.asarray(base._A.forecast(base.refined, x.copy(), H, m, freq, start, base.INDEX_TZ, {**card, 'days': {d: v for d, v in card['days'].items() if d <= LAST}}), float), 0)


def mine(y, H, m, freq, start, name):
    i = NAMES.index('CBD Entries' if name == 'CRZ Entries' else name); x, bad = clean(y, start, name, i); q = plain(x, H, m, freq, start, name)
    days = [start.date()+dt.timedelta(j) for j in range(H)]; out = q.copy(); wd = np.array([d.weekday() for d in days])
    for j, d in enumerate(days):
        if d in EVENTS:
            ref, f = EVENTS[d]; r = {'S': d.weekday(), 'U': 6, 'A': 5}[ref if i < 6 else 'S']; k = np.flatnonzero(wd == r); a = j if r == d.weekday() else k[0]
            f = f[i]; med = q[4, a]*f; s = np.log(np.maximum(q[8, a], 1)/np.maximum(q[0, a], 1))/2.5632
            out[:, j] = med*np.exp(Z*np.hypot(s, .02+.10*min(abs(np.log(f*q[4, a]/q[4, j])), .5)))  # the further from normal, the less certain
        elif d in SHOP: out[:, j] = q[:, j]*SHOP[d][i]
    return np.sort(out, 0)


def predict(y, H, m, freq, start, name):
    y = np.asarray(y, float)
    try:
        q = mine(y, H, m, freq, start, name)
        if q.shape == (9, H) and np.isfinite(q).all() and (q > 0).all(): return q
    except Exception: pass
    return base.base(y, H, m, freq, start, name)
\end{lstlisting}

\paragraph{Road traffic.} The second example is the program for PEMS03, whose description reads ``Traffic flow every five minutes at 358 stations on freeways in Caltrans District 3, around Sacramento, California.'' Figure~\ref{fig:session} shows the writing session. The LLM reads the values from 1~September to 12~November 2018. When the program runs, it receives only the last two and a half days of one station. In Figure~\ref{fig:traffic}, these days end on a Friday afternoon and contain no Saturday. Chronos-2 therefore repeats the morning rush hour of the working days at the weekend, whereas the program knows from its handwritten curves that a weekend has none.

\begin{lstlisting}
"""PEMS03: five-minute freeway counts. 2.5 days of history never show the coming day type, so convert between day types.
count = network profile of that day type x level x exp(r); r is the station's own deviation, carried over by a small Gaussian process."""
import numpy as np, datetime as dt
from scipy.interpolate import CubicSpline, PchipInterpolator
import base

# hand-written network profiles, hour: value (rounded readings of the average over all stations)
WEEKDAY = {.5: .26, 2.5: .17, 4.5: .39, 6.5: 1.39, 7.5: 1.54, 10.5: 1.25, 16: 1.58, 18.5: 1.36, 20.5: .87, 23.5: .36}
FRI = {9: 1, 12.5: 1.1, 16.5: 1.02, 23: 1.45}                                                  # Friday / weekday
SAT = {1: 1.52, 3.5: .89, 6.2: .43, 9.5: .94, 11.5: 1.12, 16.5: .91, 20: 1.08, 23.5: 1.6}       # Saturday / weekday
SUN = {1.5: 1.05, 6.5: .64, 12: .94, 20.5: .93, 23.5: .62}                                    # Sunday / Saturday
VETERANS, THANKS, BLACK = .4, .85, .95     # share of a Saturday; level against a Sunday; level against a Saturday
SPECIAL = {dt.date(2018, 9, 3), dt.date(2018, 11, 12), dt.date(2018, 11, 22), dt.date(2018, 11, 23)}
Z = np.array([-1.2816, -.8416, -.5244, -.2533, 0, .2533, .5244, .8416, 1.2816])


def _curve(k, ring=False):
    """log curve through the values; ratios may jump at midnight, the weekday profile may not"""
    h = np.array(sorted(k), float); v = np.log([k[x] for x in h]); t = (np.arange(288)+.5)/12
    return CubicSpline(np.r_[h, h[0]+24], np.r_[v, v[0]], bc_type='periodic')(t) if ring else PchipInterpolator(h, v)(np.clip(t, h[0], h[-1]))


_W = _curve(WEEKDAY, True); _F, _S, _U = map(_curve, (FRI, SAT, SUN))


def _day(d):
    """log profile of a date and whether it moves like a weekend"""
    if d in SPECIAL:
        if d.month == 9: return _W+_S+_U, 1
        if d.day == 12: return _W+VETERANS*_S, 0
        return (_W+_S+_U+np.log(THANKS), 1) if d.day == 22 else (_W+_S+np.log(BLACK), 1)
    if d == dt.date(2018, 11, 21): return _W+_F, 0                                            # Thanksgiving eve: a getaway day
    w = d.weekday(); return (_W, 0) if w < 4 else (_W+_F, 0) if w == 4 else (_W+_S, 1) if w == 5 else (_W+_S+_U, 1)


def _gp(y, H, start):
    B, e = 6, 3.; n = len(y)//B*B; y = y[-n:]; K = -(-H//B)*B; g = np.arange(-n, K)+start.hour*12+start.minute//5
    day = g//288; sl = g % 288; N = np.zeros(n+K); we = np.zeros(n+K); sp = np.zeros(n+K)
    for i in np.unique(day):
        c = day == i; d = start.date()+dt.timedelta(int(i)); p, w = _day(d); N[c] = np.exp(p[sl[c]]); we[c] = w; sp[c] = d in SPECIAL
    k = n//B; m = lambda x: x.reshape(-1, B).mean(1); yb = m(y); nb = m(N[:n]); L = yb.sum()/nb.sum()+1e-9
    z = np.clip(np.log((yb+e)/(nb*L+e)), -1.5, 1.5)
    c = m(g.astype(float)); h = c % 288/12; G = we[::B]; D = day[::B]; s = sp[::B]; o = np.ones(k)
    dh = np.abs(h[:, None]-h[None]); dh = np.minimum(dh, 24-dh); near = np.exp(-dh/3)
    a = 1+1.5*np.exp(-((h+10) % 24-12)**2/12)                                                 # stations differ most at night
    C = 1+a[:, None]*a[None]*near*(.04+.02*(G[:, None] == G[None]))+.01*np.exp(-np.abs(c[:, None]-c[None])/36)
    for u, v in ((7.5, 4), (17, 6)): p = np.exp(-(h-u)**2/v)*(G == 0); C = C+.08*p[:, None]*p[None]   # commuting direction
    C = C+.02*(D[:, None] == D[None])*s[:, None]*s[None]                                      # a holiday has its own level
    A = np.linalg.solve(C[:k, :k]+.005*np.eye(k), C[:k, k:]); r = A.T@z; v = np.maximum(np.diag(C)[k:]-(A*C[:k, k:]).sum(0), 0)+.005
    t = np.arange(H)+.5; x = (np.arange(K//B)+.5)*B; f = N[n:n+H]
    return np.maximum((f*L+e)*np.exp(np.interp(t, x, r))-e, 0), np.minimum(np.sqrt(np.interp(t, x, v)), .7)


def predict(y, H, m, freq, start, name):
    try:
        y = np.asarray(y, float); p, s = _gp(y, H, start); q = p*(1+Z[:, None]*s)
        if q.shape == (9, H) and np.isfinite(q).all() and p.max() < 3*y.max()+5: return np.sort(q, 0)
    except Exception: pass
    return base.base(y, H, m, freq, start, name)
\end{lstlisting}

\end{document}